\documentclass[]{posthog}

\usepackage{amsmath}
\usepackage{amssymb}
\usepackage{arydshln}
\usepackage{makecell}
\usepackage{pifont}
\usepackage{tabularx}
\usepackage{wrapfig}
\usepackage{enumitem}
\usepackage{dblfloatfix}
\usepackage{pgfplots}
\usepackage{float}
\usepackage{placeins}
\usepackage{pgfplotstable}
\usepgfplotslibrary{groupplots}
\usetikzlibrary{calc,shapes.geometric}
\pgfplotsset{compat=1.18}

\newcolumntype{C}{>{\centering\arraybackslash}p{0.19\textwidth}}
\newcolumntype{D}{>{\centering\arraybackslash}p{0.24\textwidth}}
\newcolumntype{Y}{>{\centering\arraybackslash}X}

\title{UX-JEPA: Dense Features and World Modeling for Variable-Rate User Web Sessions}

\author[1]{Nicholas Waltz}
\author[1]{Robbie Coomber}
\author[1]{Marcus Hof}
\author[1]{Alex Lebedev}

\affiliation[1]{PostHog AI Research}

\abstract{%
Self-supervised visual encoders like DINOv3 and V-JEPA 2.1 produce strong semantic representations on natural images and video, yet are a poor fit for user session recordings of web interfaces, where semantic content is sparse against flat backgrounds and visual changes are aperiodic and driven by actions. This limits their downstream use in multimodal LLMs that have to reason over long web recordings to understand user experience (UX). We introduce \textbf{UX-JEPA}, a self-supervised visual encoder trained on large-scale user web session recordings and webpage snapshots that learns dense spatio-temporal features aligned with web interfaces. UX-JEPA adapts joint-embedding predictive architectures through (a) a \textbf{Dense Prototype-Predictive Loss} replacing smooth $\ell_1$ regression in which flat backgrounds dominate capacity, (b) native \textbf{Variable-Rate} handling via continuous spatio-temporal RoPE, (c) a shallow \textbf{Strided Convolutional Tokenizer} over $64{\times}64$ tiles, and (d) \textbf{Patch-aligned Text-embedding Supervision}. Across 24 frozen-backbone web benchmarks spanning extraction, visual grounding, screenshot-to-code, segmentation, and multistep agentic tasks, \textbf{UX-JEPA} outperforms both video encoders (V-JEPA 2.1, V-JEPA 2) and large-scale image encoders (SigLIP 2, DINOv3) on average at a matched token count. We also show that training an action-conditioned predictor over frozen UX-JEPA representations yields an action-discriminative latent world model of web interactions, a step towards long-horizon UX reasoning and browser-use agents.
}

\date{\today}
\correspondence{\email{nicholas.w@posthog.com}}

\begin{document}

\maketitle

\begin{figure}[b!]
    \centering
    \includegraphics[width=0.91\textwidth]{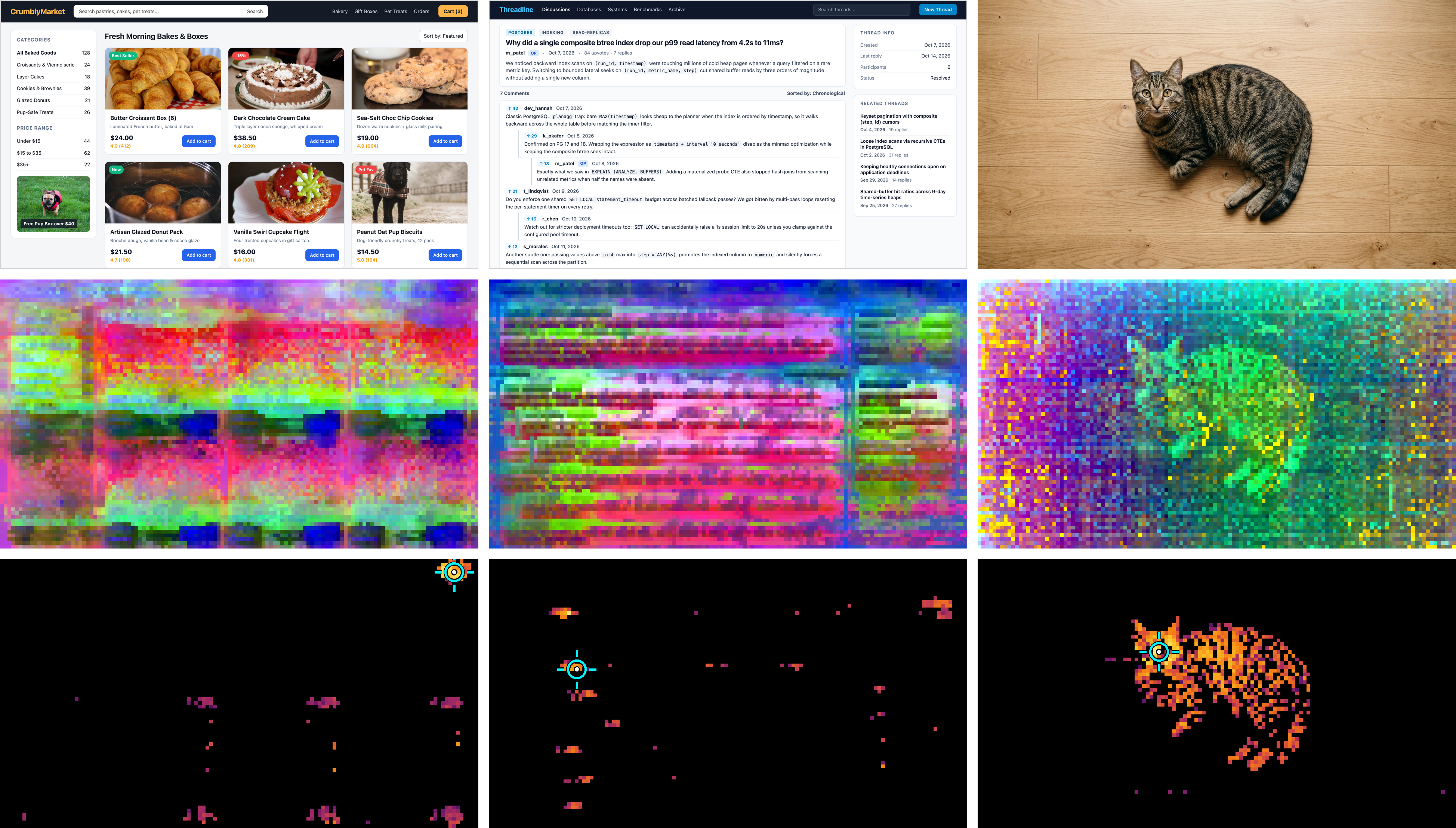}
    \caption{%
        Demonstration of dense features on $8192\times4608$ inputs.
        Top: original image, middle: the first three principal components mapped into RGB, bottom: cosine similarity between the patch grid and a target patch above a chosen threshold.
        UX-JEPA isolates buttons, dates and image subjects.
        UX-JEPA is never trained on natural images that are not embedded in websites.
    }
    \label{fig:hero}
\end{figure}

\section{Introduction} \label{sec:intro}

Self-supervised learning can produce strong visual representations without manual labels~\citep{oquab2023dinov2,simeoni2025dinov3,assran2025vjepa2,murlabadia2026vjepa21}, by utilizing inherent modes in the data distribution effectively~\citep{assran2023uniform}. 
Dense image encoders such as DINOv2 and DINOv3~\citep{oquab2023dinov2,simeoni2025dinov3} and video encoders such as V-JEPA~2 and V-JEPA~2.1~\citep{assran2025vjepa2,murlabadia2026vjepa21} have shown that scaling pretraining compute yields excellent dense features and downstream semantic performance.

Separately, with the advances in frontier multimodal LLMs, an increasingly important application is understanding graphical user interfaces for front-end design and computer use. Another emerging use case is to analyze long recordings of users interacting with websites to improve user experience (UX) by surfacing friction, broken flows, and usability bottlenecks.

Recently, joint-embedding predictive architectures have emerged as the state-of-the-art approach for achieving dense spatio-temporal representations for video data~\citep{assran2025vjepa2,murlabadia2026vjepa21}. Yet, despite their success on natural video data, applied unaltered, this approach handles web sessions poorly. Unlike natural images and video, web interfaces are highly \emph{mode-concentrated}: most of a viewport consists of flat backgrounds and whitespace, while the semantically important signal sits in small controls, icons, and dense text.
Under standard smooth $\ell_1$ latent regression, flat background regions dominate the objective and starve rare interactive elements of representation capacity.
Additionally, user sessions are \emph{variable-rate and action-driven}: the on-screen visible state includes long static pauses while users read and brief bursts of DOM updates as users click, type, and scroll.
Constant frame-rate video encoding is therefore ill-suited as it wastes tokens re-encoding unchanged screens. Relatedly, reading text and small UI targets requires high spatial resolution, where conventional $16\times 16$ linear patchification produces high token counts per frame. Encoding hours of user sessions at usable resolutions therefore becomes prohibitively expensive.

In this work, we introduce \textbf{UX-JEPA}, a self-supervised joint-embedding predictive architecture designed around action-driven web recordings.
UX-JEPA adapts dense JEPA pretraining~\citep{murlabadia2026vjepa21} in the following ways:
\begin{itemize}[leftmargin=*, itemsep=2pt, topsep=4pt]
    \item \textbf{Dense prototype-predictive loss.} We replace continuous $\ell_1$ regression with globally Sinkhorn-normalized prototype prediction following SwAV~\citep{caron2020swav} over both masked and visible tokens.
    \item \textbf{Compute efficient encoding.} UX-JEPA is trained for compute efficient encoding of long session recordings. We natively handle variable-rate recordings by deduplicating frames around user actions and encoding continuous millisecond timestamps alongside spatial tile coordinates via a 4D axial RoPE. We further replace the standard $16\times 16$ patchify tokenizer with a shallow three-stage strided convolutional stem over $64\times 64$ tiles, operating at up to $2048\times 2048$ resolution at under $1/16$th the trunk compute.
    \item \textbf{Patch-aligned text supervision.} We anchor on-screen text representations using an auxiliary cross-attention line head that predicts frozen text embeddings from bounding-box centers directly on the patch grid.
\end{itemize}

Trained on a mixed corpus of de-identified user session recordings, rendered web pages, and web text templates, UX-JEPA learns dense spatio-temporal features that separate interactive controls, dates, text blocks, and embedded visual content (Figure~\ref{fig:hero}).
Under a matched token count (one token per $64\times 64$ region) and a frozen-backbone protocol across 24 held-out web benchmarks covering visual grounding, page extraction, screenshot-to-code, segmentation, and multistep agentic web tasks, UX-JEPA outperforms both video encoders (V-JEPA~2.1) and large-scale image encoders (SigLIP~2 and DINOv3) using $24\times$ and $64\times$ less pretraining compute than SigLIP~2-Giant and DINOv3-7B, with the largest margins on VisualWebBench element grounding (+25.9 pts over DINOv3-7B) and 5-shot SWDE (+15.7 pts).
Beyond frozen probes, training a frame-causal action-conditioned predictor over frozen UX-JEPA embeddings (\textbf{UX-JEPA AC}) yields an action-discriminative latent world model of web interactions.

\section{Method} \label{sec:method}

\subsection{Preliminaries and Challenges of Web Sessions} \label{sec:method:prelim}

Joint-Embedding Predictive Architectures (JEPAs)~\citep{lecun2022path,assran2023ijepa,bardes2024vjepa,assran2025vjepa2} learn representations by predicting latent embeddings of masked target regions from visible context. Given an input sequence $x$ partitioned into visible tokens $x_V$ and masked target positions $\Delta_M$, a context encoder $E_\theta$ encodes $x_V$, and a predictor $P_\varphi$ maps $E_\theta(x_V)$ and masked positional queries $\Delta_M$ to predicted target embeddings. Targets are produced by an exponential moving average (EMA) teacher encoder $E_{\bar{\theta}}(x)$ evaluated on the unmasked input and a stop-gradient is applied to the teacher. V-JEPA~2.1~\citep{murlabadia2026vjepa21} extends this formulation with multi-modality tokenization, multi-layer deep supervision across multiple teacher depths, and a distance-weighted loss on visible context tokens to sharpen dense spatial features.

In ablations, we find that directly transferring $\ell_1$-regressed video JEPAs to web session recordings underperforms:
\begin{enumerate}
    \item \textbf{Mode-concentrated visual statistics.} Web interfaces are dominated by low-entropy regions (whitespace, background), with concentrated high-information UI widgets and text. Under $\ell_1$ feature regression, gradients are spent interpolating backgrounds rather than learning fine-grained semantic distinctions across controls and text.
    \item \textbf{Variable-rate, event-driven dynamics.} User interactions are bursty, separated by idle intervals ranging from tens of milliseconds to hours. Fixed-FPS sampling fails to leverage this efficiently.
    \item \textbf{High-resolution tokenization cost.} Reading web text and icons requires resolutions of $1024^2$ to $2048^2$. A standard $16\times 16$ patchify stem yields $4{,}096$ to $16{,}384$ tokens per frame alone and makes long multi-frame sessions prohibitively expensive while providing no local inductive bias for UI elements and glyphs.
\end{enumerate}

\subsection{UX-JEPA Pretraining} \label{sec:method:pretrain}

\begin{figure}[t]
    \centering
    \includegraphics[width=\textwidth]{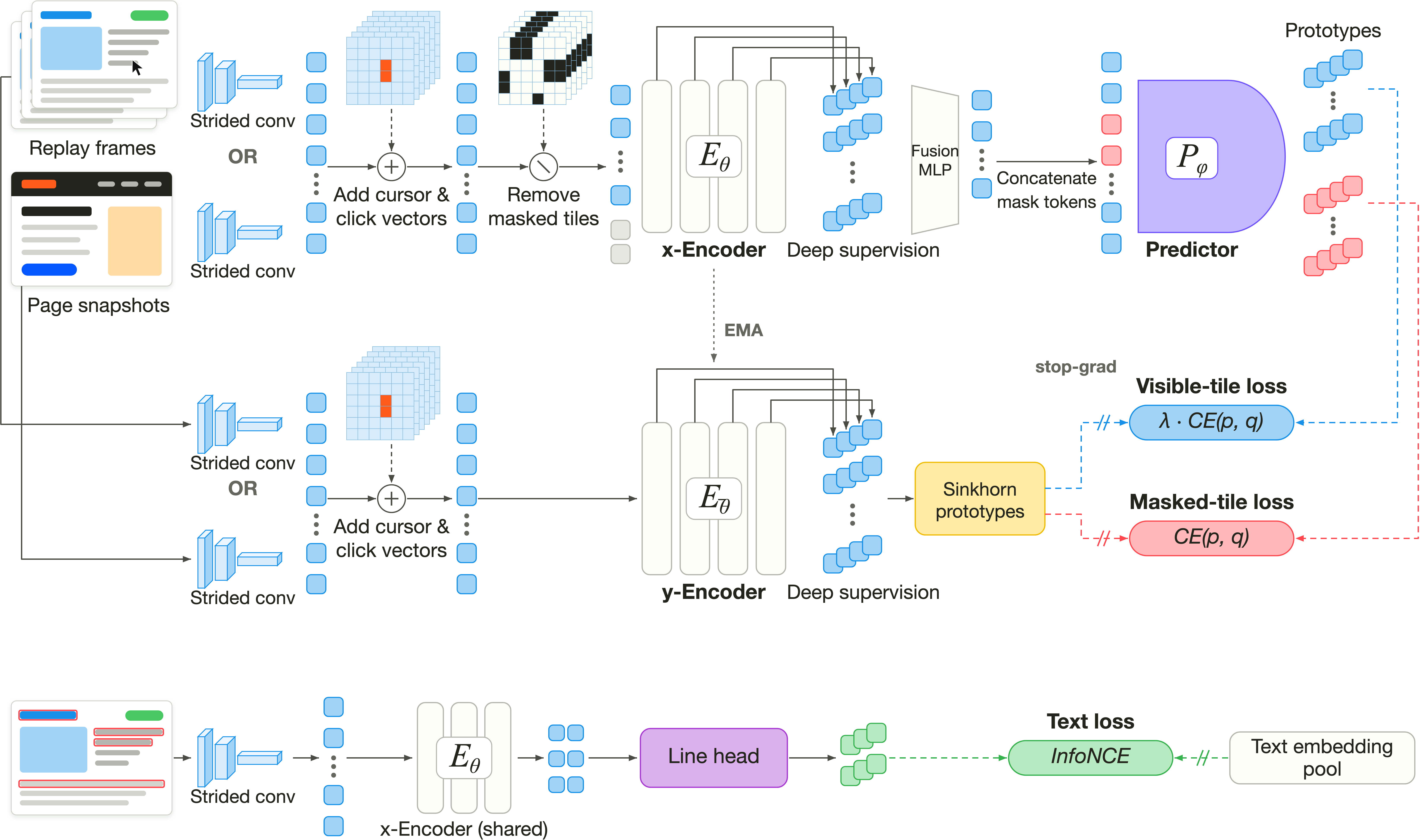}
    \caption{UX-JEPA architecture.}
    \label{fig:architecture}
\end{figure}

UX-JEPA combines the dense multi-modal, multi-layer predictive framework of V-JEPA~2.1~\citep{murlabadia2026vjepa21} with online prototype self-labeling and Sinkhorn-Knopp centering from SwAV~\citep{caron2020swav} and the DINO family~\citep{caron2021dino,zhou2021ibot,oquab2023dinov2,simeoni2025dinov3}. It is trained on a multi-modal mixture of web session recordings and webpage snapshots. The overall architecture is illustrated in Figure~\ref{fig:architecture}.

\paragraph{Prototype-predictive loss.}
Rather than regressing continuous teacher features under an $\ell_1$ norm, we generalize the JEPA objective to cross-entropy over a learned prototype codebook:
\begin{equation}
    \mathcal{L}_{\text{JEPA}}(\theta, \varphi, \psi)
    = \mathbb{E}_{i \in M}\!\left[
        \mathrm{CE}_{\text{proto}}\!\left(
            P_\varphi\!\left(E_\theta(x_V), \Delta_M\right)_i,\,
            \operatorname{sg}\!\left(E_{\bar{\theta}}(x)_i\right)
        \right)
    \right]
    + \lambda_{\text{vis}}(t)\, \mathcal{L}_{\text{vis}},
    \label{eq:proto_jepa}
\end{equation}
where $E_{\bar{\theta}}(x)_i \in \mathbb{R}^{L D}$ concatenates normalized features from $L=4$ supervised encoder layers (depths $13, 22, 31, 40$ in a 40-layer trunk), and $\mathcal{L}_{\text{vis}}$ applies the same prototype cross-entropy to visible context tokens $i \in V$ weighted by spatial-temporal distance to the nearest masked token, $w_i = \max\!\left(d(i, M)^2, 1\right)^{-1/4}$~\citep{murlabadia2026vjepa21}, with coefficient $\lambda_{\text{vis}}(t)$ ramped in after initial pretraining.

A prototype head $h_\psi$ projects features through an MLP onto an $\ell_2$-normalized bottleneck and computes cosine logits against a codebook of $K = 65{,}536$ unit-norm prototypes. On the teacher side, logits are converted into balanced soft cluster assignments $q_i$ at sharpening temperature $\tau_t$ via $3$ distributed Sinkhorn-Knopp iterations~\citep{sinkhorn1967concerning,cuturi2013sinkhorn} following SwAV~\citep{caron2020swav}. The student matches $q_i$ via cross-entropy over its prototype logits $\hat{z}_i$ at temperature $\tau_s$:
\begin{equation}
    \mathrm{CE}_{\text{proto}}(\hat{z}_i, q_i)
    = -\sum_{k=1}^{K} q_{i,k} \log
      \frac{\exp(\hat{z}_{i,k} / \tau_s)}{\sum_{j=1}^{K} \exp(\hat{z}_{i,j} / \tau_s)}.
    \label{eq:proto_ce}
\end{equation}

Across all ablations, replacing $\ell_1$ regression with prototype cross-entropy improves downstream semantic quality (Section~\ref{sec:results:proto}).

\paragraph{Content-aligned masking.}
Consistent with prior findings that informed masking distributions produce stronger semantic representations~\citep{kakogeorgiou2022attmask,li2022semmae,bandara2023adamae}, we align the short-range masking regime in V-JEPA~2.1~\citep{bardes2024vjepa,murlabadia2026vjepa21} with the page content, of which we have bounding boxes available at data preparation time. Like V-JEPA~2.1, we mask spatial blocks throughout the full time tube. We land on the following:
\begin{itemize}
    \item \textbf{Short-range content-aligned masking:} $16$ spatiotemporal blocks, each covering a spatial area fraction of $0.05$ of the tile grid, with every block center anchored on a tile intersecting a non-empty UI content bounding box.
    \item \textbf{Long-range random masking:} $3$ large blocks, each covering a spatial area fraction uniformly sampled in $[0.5, 0.6]$, placed uniformly at random without content anchoring.
\end{itemize}
We find that by aligning short-range masks with content boxes we achieve superior downstream features compared to purely random masking. Webpage snapshots are exclusively masked using this short-range regime.

\paragraph{Head sharing and prototype stability.}
Careful head parameterization is crucial for stable prototype training. We instantiate two prototype heads: a single \emph{shared mask head} serving all masked target tokens across both masking regimes and modalities, and a dedicated \emph{visible head} for visible context tokens. In ablations, disentangling masked targets into separate per-mask prototype heads or combining the heads for visible context targets and masked targets consistently resulted in representation collapse.
\begin{enumerate}
    \item \textbf{Visible head learning-rate cap.} As in V-JEPA~2.1, visible-token supervision is ramped in after a few epochs of exclusively supervising masked patches. Given that the visible context has not received any supervision when context supervision starts, the visible prototype head is very collapse-prone. We find that capping the visible head's learning rate at a fraction of the scheduled learning rate allows stable visible-token supervision.
    \item \textbf{Codebook freezing.} We freeze the prototype codebook weights for the first epoch after each head activates while its MLP trains.
    \item \textbf{Constant sharpening temperatures and no head EMA.} Unlike DINOv2~\citep{oquab2023dinov2}, we found that both a teacher temperature warmup and updating the teacher's prototype head via EMA led to representation collapse. Instead, we train with fixed temperatures $\tau_s = 0.11$ and $\tau_t = 0.05$ throughout and follow the original approach in SwAV where the teacher's head is an exact copy of the student's head.
\end{enumerate}

\paragraph{Text supervision.}
To ground visual features directly in on-screen language, we add an auxiliary contrastive InfoNCE loss~\citep{oord2018cpc} trained over visible text lines extracted from recordings and pages. A lightweight cross-attentive latent pooler ($d = 512$, $8$ heads) forms one learned query per text line from an encoding of its bounding box center and frame offset and a modality embedding (recording vs.\ page). Queries cross-attend only to the encoder patch tokens intersecting that line's bounding box. The result is projected to an $\ell_2$-normalized vector $v_\ell$, and aligned with a precomputed frozen text embedding $e_\ell$ at temperature $\tau_{\text{text}} = 0.05$:
\begin{equation}
    \mathcal{L}_{\text{text}}
    = -\frac{1}{|\mathcal{B}_{\text{line}}|}
      \sum_{\ell \in \mathcal{B}_{\text{line}}}
      \log \frac{\exp(v_\ell^\top e_\ell / \tau_{\text{text}})}
                {\sum_{m \in \mathcal{P}} \exp(v_\ell^\top e_m / \tau_{\text{text}})},
    \label{eq:text_nce}
\end{equation}
where $\mathcal{P}$ denotes the pool of candidate text lines drawn across clips in the step. We did not find any meaningful gains from also including a reverse InfoNCE loss direction. The total pretraining objective is $\mathcal{L} = \mathcal{L}_{\text{JEPA}} + \lambda_{\text{text}}\,\mathcal{L}_{\text{text}}$ with $\lambda_{\text{text}} = 1$.

\paragraph{Strided convolutional tokenizer stem.}
We replace the standard single-layer $16\times 16$ patchify stem with a three-stage strided convolutional stem (see~\citealp{xiao2021earlyconv}) operating on $64\times 64$ tiles, normalized per stage as in ConvNeXt~\citep{liu2022convnet}. For recordings, the first convolution operates over tubelets of $2$ frames packed as a 6-channel 3D convolution. For webpage snapshots, we use a 3-channel single-frame (2D) convolution. This allows UX-JEPA to process high-resolution viewports cheaply while discarding redundant background regions. During ablations we found that the convolutional stem is prone to growing large ballast channels that sit orders of magnitude above the mean. This is further investigated in Appendix~\ref{app:ballast-channels}. By normalizing the stem tokens with Dynamic Tanh (DyT)~\citep{zhu2025dyt} before the backbone, this effect is tamed. The transformer trunk retains standard LayerNorm. Extending DyT throughout the trunk was not investigated.

\paragraph{Variable-rate positioning, cursor conditioning, and backbone details.}
We support irregular frame intervals and varying viewport aspect ratios natively by using a continuous 4D axial RoPE~\citep{su2021roformer,wang2024qwen2vl} over $(t_{\text{first}}, t_{\text{last}}, y, x)$, where $t_{\text{first}}, t_{\text{last}}$ are continuous timestamps in milliseconds relative to clip start and $(y, x)$ are tile-grid coordinates. Frequencies are interleaved across attention head ladders, with $4$ pairs per head left unrotated (NoPE). To further deduplicate, we remove the cursor from the visual stream and reinject it after the stem by adding two zero-initialized learned embeddings to the tile occupied by the mouse cursor in each tubelet's two frames, together with two learned click embeddings. We train with DropPath~\citep{huang2016stochastic}, LayerScale~\citep{touvron2021cait}, and add register tokens~\citep{darcet2024registers} in both the encoder trunk ($4$ registers) and the predictor ($1$ register).

\subsection{Training Infrastructure and Systems} \label{sec:method:training}

We trained UX-JEPA on $32\times$ NVIDIA H200 GPUs for $11$ days ($105\text{k}$ optimizer steps) using \texttt{bfloat16} mixed precision and DistributedDataParallel (DDP). Appendix~\ref{app:hyperparams} lists all hyperparameters.

\paragraph{Variable-length sequence packing and load balancing.}
Because web sessions vary widely in size and length, padding clips to a fixed grid wastes substantial compute. Instead, we pack variable-length clips, static pages, and register tokens contiguously into flat 1D microbatches delimited by cumulative sequence offsets~\citep{dehghani2023navit}, and execute self-attention and cross-attention via unpadded variable-length attention (\texttt{varlen\_attn}) backed by FlashAttention-4 (CuTe)~\citep{zadouri2026flashattention4}.

\paragraph{Custom Triton kernels.}
To keep pretraining fast and memory-bounded, we rely on a suite of custom Triton~\citep{tillet2019triton} kernels, including stem projection and gathering, Sinkhorn-Knopp normalization, and row-streamed cross-entropy. We also apply selective activation checkpointing to avoid recomputing FlashAttention during the backward pass.

\section{Data Preparation} \label{sec:data}

We pretrain UX-JEPA on a combined corpus of $10\text{M}$ web session recordings, $50\text{M}$ rendered Common Crawl websites, and $50\text{M}$ template-rendered pages from Ultra-FineWeb~\citep{wang2025ultrafineweb} and FineWeb-2~\citep{penedo2025fineweb2}. Pairing real interaction recordings with large-scale static webpages and text-dense renders exposes the model to both multi-step temporal UI dynamics and broad layout, domain, and multilingual typographic diversity.

\paragraph{Session recordings.}
Our dynamic corpus consists of $10\text{M}$ opted-in user sessions captured in the \texttt{rrweb} format, which serializes initial DOM snapshots, incremental DOM mutations, viewport changes, and user interaction streams (pointer motion, clicks, scrolls, and inputs) as JSONL. Before rendering, every session passes through a fail-closed de-identification pipeline that strips PII from DOM text, URLs, and embedded visual assets. In particular, we scrub all text of PII using a suite of privacy filter classifiers and long name lists, redact all numbers and emails, and apply a generative facial replacement. From each recording, we identify candidate capture timestamps around DOM mutations and user actions and replay them in headless Chromium at mixed resolution, scaling the longer side to either $1024\text{ px}$ or $2048\text{ px}$. Rendered frames are then deduplicated and capped at a maximum of $128$ frames per session. Alongside pixels, we record content-wrapper and visible text-line bounding boxes directly from the rendered DOM and embed all visible text lines offline using \texttt{Harrier-0.6B}~\citep{microsoft2026harrier} for auxiliary text supervision.

\paragraph{Common Crawl websites and rendered text corpora.}
To expand visual coverage across web domains, layouts, and styling frameworks beyond session recordings, we supplement the recordings with $50\text{M}$ webpages drawn from Common Crawl~\citep{commoncrawl}. Each page is rendered in headless Chromium at four distinct scroll offsets. Pages are rendered from the public Common Crawl WARC archives rather than fetched live, and robots.txt and text-and-data-mining opt-outs are respected.
To strengthen fine-grained typographic and multilingual visual reading, we sample $50\text{M}$ documents from Ultra-FineWeb~\citep{wang2025ultrafineweb} and FineWeb-2~\citep{penedo2025fineweb2}. Each document is embedded into a diverse library of $300$ HTML/CSS web templates, then rendered at four scroll offsets. Both web corpora pass through the same de-identification pipeline as the recordings, and all three corpora are used under their respective terms of use and licenses.

\paragraph{Split hygiene and contamination control.}
All session recordings are partitioned using a strict site-disjoint $90/10$ train/validation split so no website appears in both pretraining and evaluation. Static web corpora and downstream benchmarks further undergo exact SHA-256 content deduplication and domain-, website-, merchant-, or application-level isolation. The Common Crawl pretraining pages do not overlap with the websites of any downstream benchmark.

Full sampling rules, de-identification stages, and split controls are detailed in Appendix~\ref{app:data}.

\section{Investigations and Results} \label{sec:results}

\subsection{Ablation Studies} \label{sec:ablations}

To monitor representation quality during development, we evaluate frozen embeddings with a suite of classification and language-model probes on held-out websites derived from recording metadata (detailed in Appendix~\ref{app:probes}). All ablation runs were trained for at least 30k steps, or until after the visible head concludes its ramp, and evaluated on a 20--45 minute cadence.

\newcommand{\gain}[1]{{\footnotesize\textcolor{posthog-green-darker}{(#1)}}}

\begin{table}[H]
    \centering
    \begin{tabular}{l r@{\;}l}
        \toprule
        \textbf{Configuration} & \multicolumn{2}{c}{\textbf{Probe macro F1 (\%)}} \\
        \midrule
        Variable-Rate JEPA with $16\times16$ patchify & $37.0$ & \\
        \quad $+$ Strided conv $64\times64$ tokenizer & $41.1$ & \gain{$+$4.1} \\
        \quad $+$ Content-aligned masking & $41.6$ & \gain{$+$0.5} \\
        \quad $+$ Text supervision & $43.1$ & \gain{$+$1.5} \\
        \quad $+$ Prototype-predictive loss & $45.3$ & \gain{$+$2.2} \\
        \quad $+$ Multimodal corpus and data scaling & $49.7$ & \gain{$+$4.4} \\
        \bottomrule
    \end{tabular}
    \caption{Cumulative ablations of UX-JEPA components at 30k steps. Each row adds a single modification over the previous row. Probe macro F1 is the macro F1 averaged across the classification probes of the development suite (Appendix~\ref{app:probes}).}
    \label{tab:ablations}
\end{table}

\begin{figure}[H]
\centering
\begin{tikzpicture}
\begin{axis}[
    set layers,
    width=0.5\linewidth, height=0.3\linewidth,
    xmin=10000, xmax=53000,
    ymin=20, ymax=53.5,
    axis lines=left,
    axis line style={-stealth, thick, posthogfg},
    every tick label/.append style={posthogfg},
    label style={posthogfg},
    xtick={25000,50000},
    xticklabels={25k,50k},
    scaled x ticks=false,
    ytick={10,20,30,40,50},
    grid=major,
    grid style={posthogborder},
    xlabel={Training step},
    ylabel={Industry macro F1 (\%)},
    legend pos=south east,
    legend cell align=left,
    legend style={fill=none, draw=none, text=posthogfg, rounded corners=1pt},
    table/col sep=comma,
    table/empty cells with={nan},
    unbounded coords=jump,
    every axis plot/.append style={line width=1.4pt, line join=round},
]

\addplot[posthog-cobalt-darker]    table[x=step, y=prototype_predictive_loss] {assets/industry-l1-2.csv};
\addlegendentry{Prototype}

\addplot[posthog-tangerine-darker] table[x=step, y=l1_loss] {assets/industry-l1-2.csv};
\addlegendentry{$\ell_1$}

\end{axis}
\end{tikzpicture}
\caption{Ablating prototype-predictive loss vs.\ $\ell_1$ regression on held-out industry classification. The probe classifies each clip's website into one of 12 industry categories (e.g., commerce, software, or media).}
\label{fig:industry}
\end{figure}
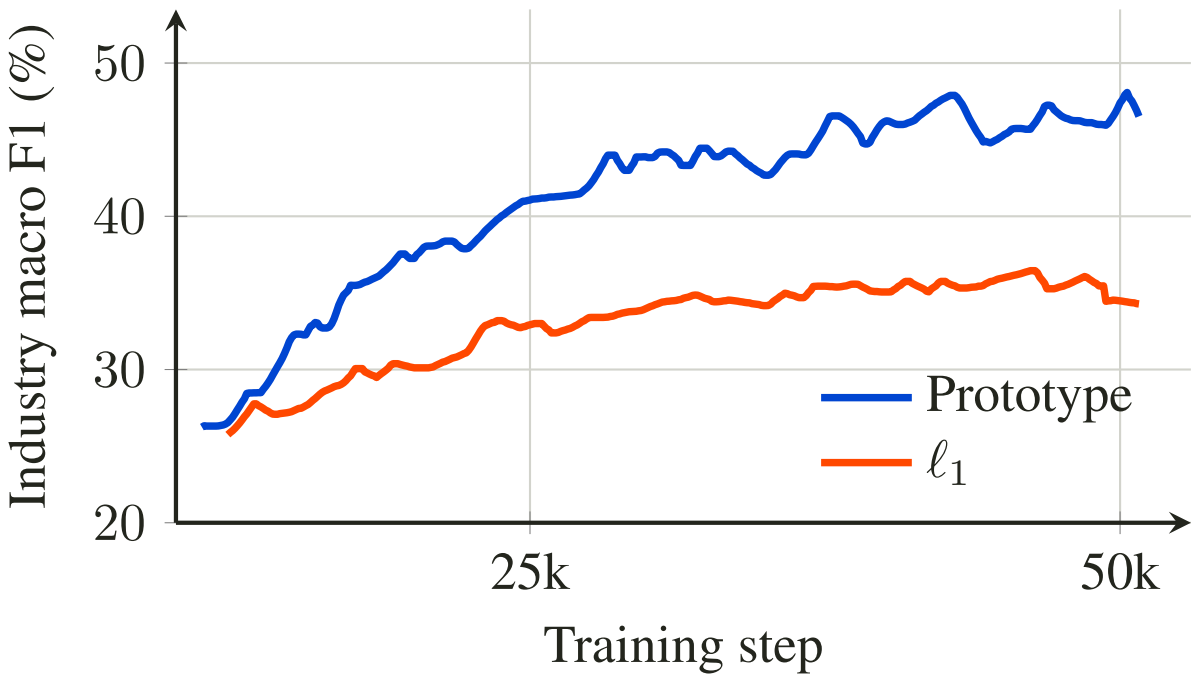

Table~\ref{tab:ablations} reports development probe scores for our cumulative ablations at a matched 30k-step budget. The baseline variable-rate JEPA adapts the V-JEPA~2.1 recipe to our data using 4D RoPE and frame deduplication and is run on 5M recordings only. The largest gains come from adding the strided convolutional tokenizer and expanding the training corpus. Also noteworthy is replacing $\ell_1$ regression with the prototype-predictive loss. Figure~\ref{fig:industry} shows an example of the downstream improvement from using prototype-predictive loss over $\ell_1$ regression during training.

\subsection{Prototype-Predictive Loss Analysis} \label{sec:results:proto}

We isolate this loss in two further experiments.

\paragraph{Final-recipe swap.}
Table~\ref{tab:proto_swap} trains the final recipe twice, once with prototype cross-entropy and once with the smooth $\ell_1$ regression of V-JEPA~2.1, keeping data, masking, schedule and all other components fixed, and evaluates both on the development probes and on a subset of the downstream benchmarks. Each recipe is evaluated and compared after 50k steps. The prototype-predictive loss improves all three metrics, most on the downstream benchmarks ($+6.85$ on VisualWebBench element grounding, $+7.59$ on SWDE).

\begin{table}[t]
    \centering
    \caption{Prototype-predictive loss versus $\ell_1$ regression: the final recipe trained with each objective, all else fixed. Both are evaluated at 50k steps. Downstream benchmarks use the matched-token protocol of Section~\ref{sec:results:setup}.}
    \label{tab:proto_swap}
    \small
    \setlength{\tabcolsep}{4pt}
    \begin{tabular}{lccc}
        \toprule
        \textbf{Objective} & \textbf{Dev probe F1} & \textbf{VWB Elem.} & \textbf{SWDE}\\
        \midrule
        $\ell_1$ regression & 47.02 & 45.94 & 23.21 \\
        Prototype-predictive loss & 50.10 & 52.79 & 30.80 \\
        $\Delta$ & 3.08 & 6.85 & 7.59 \\
        \bottomrule
    \end{tabular}
\end{table}

\paragraph{Where the capacity goes.}
Under $\ell_1$ regression, a large share of the representation encodes frame-wide background statistics rather than content. At step 50k, the center of the teacher's final-layer patch features, their per-channel mean over a batch (Figure~\ref{fig:ballast-histogram}), accounts for $\|\mu\|^2/\operatorname{tr}\Sigma = 0.61$ of the patch variance under $\ell_1$ and $0.21$ under the prototype-predictive loss (Table~\ref{tab:proto_regions}). This capacity tracks the background: across renders of the same pages at six background brightness levels, luminance explains $11.2\%$ of the variance of the mean patch embedding under $\ell_1$ and $2.4\%$ under the prototype-predictive loss at the same step, and the final UX-JEPA reaches $2.0\%$, the lowest of all encoders we tested (Appendix~\ref{app:brightness}).

\begin{table}[t]
    \centering
    \caption{Center share and brightness sensitivity under $\ell_1$ regression and the prototype-predictive loss, both at step 50k. The center $\mu$ is the per-channel mean of the teacher's final-layer patch features over a batch and $\Sigma$ their covariance. Appendix~\ref{app:brightness} defines the brightness statistics.}
    \label{tab:proto_regions}
    \small
    \begin{tabular}{lcc}
        \toprule
        \textbf{Measure} & \textbf{$\ell_1$} & \textbf{Prototype} \\
        \midrule
        Center share $\|\mu\|^2/\operatorname{tr}\Sigma$ & $0.61$ & $0.21$ \\
        Brightness variance explained (\%) & $11.2$ & $2.4$ \\
        $|r(\mathrm{PC}_1, Y)|$ & $0.96$ & $0.50$ \\
        \bottomrule
    \end{tabular}
\end{table}

\subsection{Testing Protocol} \label{sec:results:setup}

We evaluate every encoder frozen on $24$ web benchmarks (Table~\ref{tab:app_benchmarks}) at a matched token count of one token per $64\times 64$ region of the input frame: UX-JEPA encodes $64\times 64$ tiles, and the $16\times 16$ reference ViTs (V-JEPA~2.1~\citep{murlabadia2026vjepa21}, SigLIP~2~\citep{tschannen2025siglip2}, and DINOv3~\citep{simeoni2025dinov3}) encode the frame downscaled by $4\times$, so every encoder passes the same token grid to identical probes (e.g.\ $16\times 9$ for a $1024\times 576$ frame, which the baselines see at $256\times 144$). Matching tokens equalizes trunk inference cost up to model size and the cost of every downstream probe. Table~\ref{tab:results} reports results under this protocol, with probe details in Appendix~\ref{app:eval}. Table~\ref{tab:results_fullres} gives the baselines $16\times$ the tokens at full resolution.

\begin{figure}[h]
    \centering
    \input{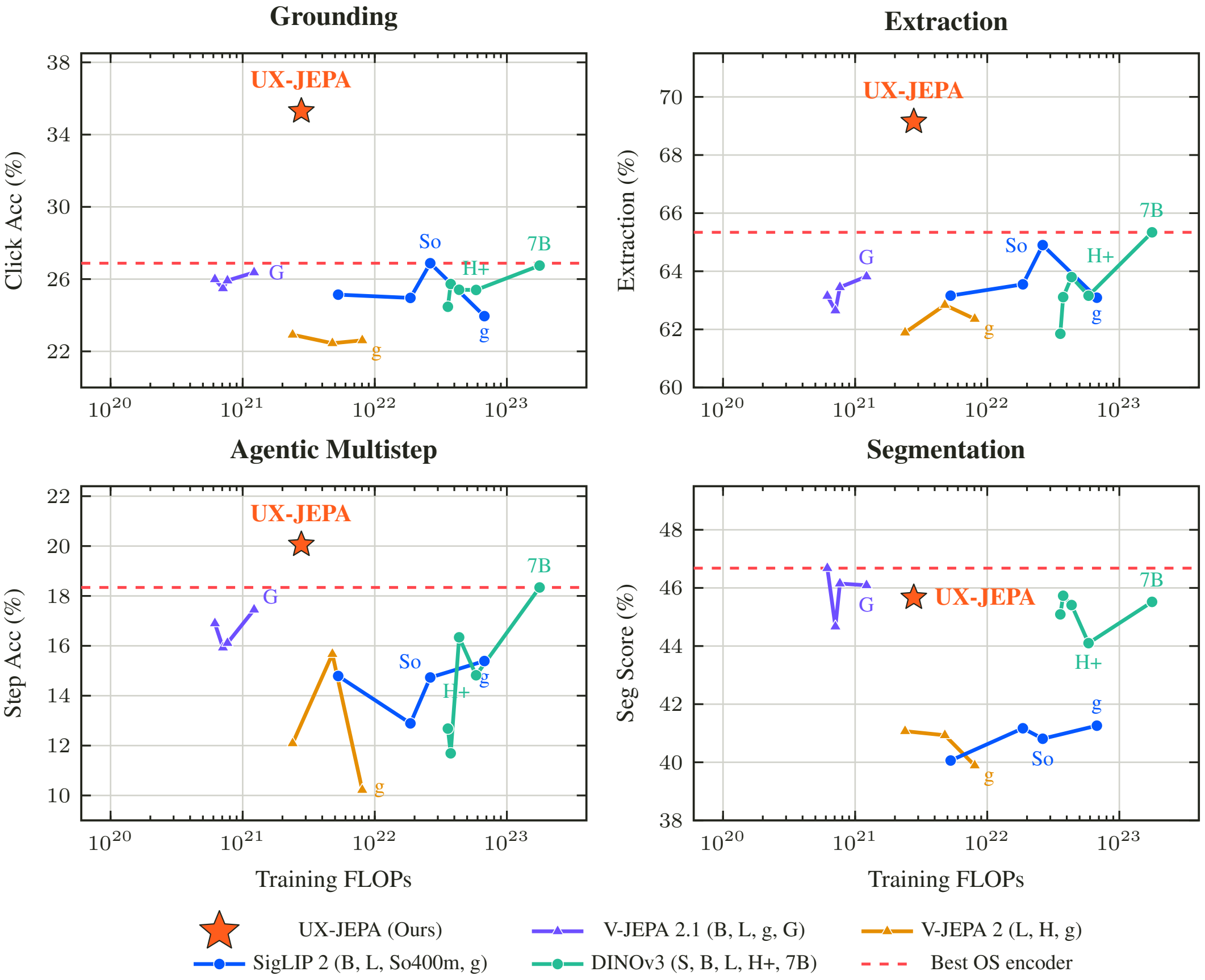}
    \caption{%
        Compute-performance across web benchmarks.
        Aggregate frozen-backbone performance versus pretraining FLOPs comparing UX-JEPA against V-JEPA~2.1-ViT-G, SigLIP~2, and DINOv3 under the matched-token protocol. UX-JEPA leads on grounding, extraction, and agentic multistep with $24\times$ and $64\times$ less pretraining compute than SigLIP~2-Giant and DINOv3-7B and compute comparable to the video encoders. Pretraining FLOPs count vision-trunk matrix multiplications under published training schedules (Appendix~\ref{app:flops}).
    }
    \label{fig:pareto}
\end{figure}

As shown in Figure~\ref{fig:pareto} and Table~\ref{tab:results}, UX-JEPA leads on grounding, extraction, and multistep agentic suites with $1.15\text{B}$ parameters and $2.8\times 10^{21}$ training FLOPs ($24\times$ fewer than SigLIP~2-Giant, $64\times$ fewer than DINOv3-7B, and $2.3\times$ more than V-JEPA~2.1-ViT-G, Appendix~\ref{app:flops}), while natively processing up to $128$ variable-rate frames spanning up to $4\text{ hours}$ of session duration (compared to $64$ frames / $16\text{ s}$ for V-JEPA~2.1 and single frames for SigLIP~2 and DINOv3).

\begin{table}[t!]
    \centering
    \small
    \setlength{\tabcolsep}{5pt}
    \renewcommand{\arraystretch}{0.94}
    \begin{tabular}{lcccc}
        \toprule
        \textbf{Metric} & \begin{tabular}[c]{@{}c@{}}\textbf{UX-JEPA}\\[-2pt]{\scriptsize(video / img)}\end{tabular} & \textbf{V-JEPA 2.1-ViT-G} & \textbf{SigLIP 2-Giant} & \textbf{DINOv3-7B} \\
        \midrule
        Parameters & $\nm{1.15\text{B}}$ & $\nm{2.00\text{B}}$ & $\nm{1.10\text{B}}$ & $\nm{6.70\text{B}}$ \\
        Effective tile size & $\nm{64{\times}64}\;(1{\times})$ & $\nm{64{\times}64}\;(1{\times})$ & $\nm{64{\times}64}\;(1{\times})$ & $\nm{64{\times}64}\;(1{\times})$ \\
        Training FLOPs & $\nm{2.8{\times}10^{21}}$ & $\bm{1.2{\times}10^{21}}$ & $\nm{6.8{\times}10^{22}}$ & $\nm{1.8{\times}10^{23}}$ \\
        Max frames & $\bm{128}$ & $\nm{64}$ & $\nm{1}$ & $\nm{1}$ \\
        Max clip duration & $\bm{4\text{h}}$ & $\nm{16\text{s}}$ & -- & -- \\
        \midrule
        \multicolumn{5}{l}{\textit{Grounding (Click / Grounding Acc, \%)}} \\
        \quad SeeClick / ScreenSpot-v2 & $\nm{18.24}\,/\,\bm{18.71}$ & $\nm{11.24}$ & $\nm{11.56}$ & $\nm{13.13}$ \\
        \quad Aria-UI & $\bm{42.49}\,/\,\nm{41.55}$ & $\nm{40.33}$ & $\nm{37.38}$ & $\nm{39.39}$ \\
        \quad OS-Atlas & $\bm{64.54}\,/\,\nm{63.79}$ & $\nm{54.89}$ & $\nm{53.93}$ & $\nm{55.68}$ \\
        \quad GroundCUA & $\bm{17.32}\,/\,\nm{16.19}$ & $\nm{9.03}$ & $\nm{8.68}$ & $\nm{8.82}$ \\
        \quad AMEX & $\nm{79.49}\,/\,\bm{79.81}$ & $\nm{74.25}$ & $\nm{71.99}$ & $\nm{74.11}$ \\
        \quad GUIEnv & $\bm{19.89}\,/\,\bm{19.89}$ & $\nm{7.20}$ & $\nm{6.88}$ & $\nm{6.13}$ \\
        \quad ScreenSpot-Pro 4K & $\bm{3.48}\,/\,\nm{3.35}$ & $\nm{2.91}$ & $\nm{3.16}$ & $\nm{2.97}$ \\
        \quad MMBench-GUI L2 6-OS & $\nm{7.51}\,/\,\bm{8.29}$ & $\nm{6.20}$ & $\nm{5.93}$ & $\nm{6.68}$ \\
        \quad VisualWebBench Elem.\ Ground & $\bm{62.23}\,/\,\nm{55.21}$ & $\nm{33.41}$ & $\nm{29.30}$ & $\nm{36.32}$ \\
        \quad VisualWebBench Action Ground & $\bm{37.86}\,/\,\nm{33.98}$ & $\nm{24.27}$ & $\nm{10.68}$ & $\nm{24.27}$ \\
        \midrule
        \multicolumn{5}{l}{\textit{Extraction \& Page Semantics (\%)}} \\
        \quad CleanEval (F1) & $\nm{92.44}\,/\,\bm{92.48}$ & $\nm{91.68}$ & $\nm{90.39}$ & $\nm{92.17}$ \\
        \quad Dragnet (Word F1) & $\bm{85.02}\,/\,\nm{83.13}$ & $\nm{79.90}$ & $\nm{76.31}$ & $\nm{82.27}$ \\
        \quad WCXB (Word F1) & $\nm{78.52}\,/\,\bm{78.57}$ & $\nm{76.82}$ & $\nm{76.72}$ & $\nm{77.48}$ \\
        \quad SWDE 8 Verticals (5-shot Page F1) & $\bm{32.70}\,/\,\nm{31.06}$ & $\nm{12.52}$ & $\nm{15.99}$ & $\nm{17.00}$ \\
        \quad Klarna (Macro Top-1) & $\bm{40.35}\,/\,\nm{39.81}$ & $\nm{35.39}$ & $\nm{38.99}$ & $\nm{39.60}$ \\
        \quad WebUI 69 ARIA Roles (Macro AUROC) & $\nm{79.24}\,/\,\nm{79.11}$ & $\nm{78.72}$ & $\nm{76.92}$ & $\bm{79.88}$ \\
        \quad Interaction2Code (Trigger-Tag AUROC) & $\bm{75.81}\,/\,\nm{68.81}$ & $\nm{71.68}$ & $\nm{66.30}$ & $\nm{68.97}$ \\
        \midrule
        \multicolumn{5}{l}{\textit{Agentic Multistep (Vision-Only Step Acc, \%)}} \\
        \quad Mind2Web Task & $\bm{19.72}\,/\,\nm{17.92}$ & $\nm{15.31}$ & $\nm{10.60}$ & $\nm{16.13}$ \\
        \quad Mind2Web Website & $\bm{13.54}\,/\,\nm{12.86}$ & $\nm{11.48}$ & $\nm{7.26}$ & $\nm{9.91}$ \\
        \quad Mind2Web Domain & $\bm{15.17}\,/\,\nm{12.09}$ & $\nm{13.28}$ & $\nm{8.08}$ & $\nm{10.76}$ \\
        \quad WebLINX IID & $\nm{28.11}\,/\,\bm{30.61}$ & $\nm{24.75}$ & $\nm{25.81}$ & $\nm{28.70}$ \\
        \quad WebLINX OOD & $\nm{18.21}\,/\,\bm{18.38}$ & $\nm{15.79}$ & $\nm{15.37}$ & $\nm{18.02}$ \\
        \quad VisualWebArena (Step Exact) & $\nm{25.60}\,/\,\nm{24.82}$ & $\nm{24.10}$ & $\nm{25.24}$ & $\bm{26.51}$ \\
        \midrule
        \multicolumn{5}{l}{\textit{Segmentation (\%)}} \\
        \quad WebSeg-20 (BCubed F1) & $\nm{52.79}\,/\,\nm{52.43}$ & $\bm{53.50}$ & $\nm{51.35}$ & $\nm{52.68}$ \\
        \quad WebClasSeg25 (FC mIoU) & $\nm{38.55}\,/\,\bm{39.11}$ & $\nm{38.67}$ & $\nm{31.17}$ & $\nm{38.35}$ \\
        \midrule
        \multicolumn{5}{l}{\textit{Screenshot-to-Code Generation (Overall Score, \%)}} \\
        \quad WebSight $\rightarrow$ HTML & $\bm{53.76}\,/\,\nm{51.15}$ & $\nm{44.48}$ & $\nm{45.74}$ & $\nm{44.56}$ \\
        \quad Design2Code Zero-Shot & $\nm{19.39}\,/\,\bm{24.05}$ & $\nm{19.22}$ & $\nm{15.58}$ & $\nm{23.58}$ \\
        \quad Design2Code-Hard & $\nm{14.26}\,/\,\nm{13.20}$ & $\bm{17.18}$ & $\nm{13.02}$ & $\nm{16.73}$ \\
        \quad Figma2Code & $\nm{24.04}\,/\,\nm{23.47}$ & $\nm{20.97}$ & $\nm{21.27}$ & $\bm{24.35}$ \\
        \midrule
        Mean over 29 tasks & $\bm{40.01}\,/\,\nm{39.10}$ & $\nm{34.80}$ & $\nm{32.81}$ & $\nm{35.69}$ \\
        \bottomrule
    \end{tabular}
    \caption{\textbf{Complete matched-token-count frozen-backbone evaluation across all 24 web benchmarks (29 evaluation tasks).} UX-JEPA reports video / image stem scores at step 105k against the largest open-source model per vision-encoder class at matched token count ($1{\times}$ tokens, $64{\times}64$ effective tile stride).}
    \label{tab:results}
\end{table}

\subsection{Frozen-Backbone Benchmark Results} \label{sec:results:benchmarks}

Across the $29$ evaluations in Table~\ref{tab:results}, UX-JEPA leads on $24$ tasks against the largest open-source model in each encoder family.

\paragraph{Grounding and agentic control.}
UX-JEPA ranks first on all $10$ spatial grounding suites, with the largest margins on dense web and GUI layouts such as VisualWebBench Element Grounding ($62.23\%$ vs.\ $36.32\%$ DINOv3-7B), VisualWebBench Action Grounding ($37.86\%$ vs.\ $24.27\%$), GUIEnv ($19.89\%$ vs.\ $7.20\%$), and OS-Atlas ($64.54\%$ vs.\ $55.68\%$), and also leads on mobile and desktop suites (AMEX $79.81\%$, Aria-UI $42.49\%$). On vision-only multistep navigation, UX-JEPA leads all three Multimodal-Mind2Web splits (Task $19.72\%$, Website $13.54\%$, Domain $15.17\%$ vs.\ best baseline $16.13\%$, $11.48\%$, $13.28\%$) as well as both WebLINX splits (IID $30.61\%$ vs.\ $28.70\%$ and OOD $18.38\%$ vs.\ $18.02\%$ for DINOv3-7B).

\paragraph{Extraction, code generation, and segmentation.}
On page semantics, UX-JEPA wins $6$ of $7$ tasks, nearly doubling the strongest baseline on 5-shot SWDE ($32.70\%$ vs.\ $17.00\%$ DINOv3-7B) and leading on Klarna ($40.35\%$ vs.\ $39.60\%$) and WCXB ($78.57\%$ vs.\ $77.48\%$). In screenshot-to-code generation, UX-JEPA improves WebSight~$\rightarrow$~HTML by $+8.0$ points ($53.76\%$ vs.\ $45.74\%$ SigLIP~2-Giant) and leads Design2Code Zero-Shot ($24.05\%$ vs.\ $23.58\%$). On dense webpage segmentation, UX-JEPA leads WebClasSeg25 ($39.11\%$ vs.\ $38.67\%$ V-JEPA~2.1-ViT-G and $38.35\%$ DINOv3-7B, $+7.9$ pts over SigLIP~2-Giant) and closely matches V-JEPA~2.1-ViT-G on WebSeg-20 ($52.79\%$ vs.\ $53.50\%$). Across suites, the video and image stems perform comparably, with the video stem slightly ahead on most web and agentic benchmarks.

\subsection{Temporal Features} \label{sec:results:history}

To test whether UX-JEPA's features carry session context beyond single frames, we rerun WebLINX~\citep{lu2024weblinx} with the textual action history removed, so the model must recover context from up to $24$ timed screenshots (mean span $189$\,s). UX-JEPA consumes the deduplicated action-timed frames with their wall-clock timestamps, and V-JEPA~2.1-ViT-G receives the same number of frames over the same interval at a fixed rate, at matched tokens, each with its own probe (Appendix~\ref{app:history}). History improves UX-JEPA by $+1.43$ points and slightly hurts V-JEPA~2.1 ($-0.56$) (Table~\ref{tab:history}). UX-JEPA also relies more on frame order, losing $4.12$ points when the history is reversed at test time against $1.64$ for V-JEPA~2.1.

\begin{table}[t]
    \centering
    \caption{WebLINX with visual history and no textual action history: vision-only macro accuracy over all test splits (\%). Reversed and shuffled permute the prior frames of the 24-frame model at test time.}
    \label{tab:history}
    \footnotesize
    \setlength{\tabcolsep}{3pt}
    \begin{tabular}{@{}lccccc@{}}
      \toprule
        \textbf{Encoder} & \textbf{1f} & \textbf{24f} & $\bm{\Delta}$ & \textbf{Rev.} & \textbf{Shuf.} \\
        \midrule
        UX-JEPA & $\bm{17.36}$ & $\bm{18.79}$ & $\bm{+1.43}$ & $14.67$ & $16.30$ \\
        V-JEPA~2.1-ViT-G & $17.18$ & $16.62$ & $-0.56$ & $14.98$ & $15.73$ \\
        \bottomrule
    \end{tabular}
\end{table}

\subsection{Diagnostic Statistics} \label{sec:results:diagnostics}

\begin{figure}[h!]
    \centering
    \begin{tikzpicture}
\begin{loglogaxis}[
    set layers,
    width=0.5\linewidth, height=0.4\linewidth,
    xmin=1, xmax=8000,
    ymin=1e-6, ymax=2,
    axis lines=left,
    axis line style={-stealth, thick, posthogfg},
    every tick label/.append style={posthogfg},
    label style={posthogfg},
    xtick={1,10,100,1000},
    xticklabels={1,10,100,1000},
    ytick={1e-6,1e-5,1e-4,1e-3,1e-2,1e-1,1},
    minor tick style={draw=none},
    grid=major,
    grid style={posthogborder},
    xlabel={Eigenvalue rank $i$},
    ylabel={Normalized eigenvalue $\lambda_i / \lambda_1$},
    table/col sep=comma,
    table/empty cells with={nan},
    unbounded coords=jump,
    every axis plot/.append style={line join=round},
]

\addplot[posthogmuted, dashed, line width=0.8pt, domain=1:6140, samples=2]
    {x^(-0.5)} node[pos=0.80, anchor=south west, xshift=2pt, yshift=4pt, font=\footnotesize, text=posthogmuted] {$\alpha = 0.5$};

\addplot[posthogmuted, dashed, line width=0.8pt, domain=1:6140, samples=2]
    {x^(-1)} node[pos=0.84, anchor=south west, xshift=2pt, yshift=4pt, font=\footnotesize, text=posthogmuted] {$\alpha = 1$};

\addplot[posthogmuted, dashed, line width=0.8pt, domain=1:6140, samples=2]
    {x^(-1.5)} node[pos=0.68, anchor=north east, xshift=-4pt, yshift=-4pt, font=\footnotesize, text=posthogmuted] {$\alpha = 1.5$};

\addplot[posthog-cobalt-darker, line width=1.5pt]
    table[x=index, y=teacher] {assets/eigenspectrum/recording-patch-eigenspectrum-plot.csv};

\end{loglogaxis}
\end{tikzpicture}
    \caption{Teacher patch 4-layer ($d=6{,}144$) eigenspectrum on held-out web recordings. Normalized eigenvalues $\lambda_k / \lambda_1$ plotted against rank $k$ with reference power-law slopes.}
    \label{fig:eigenspectra}
\end{figure}
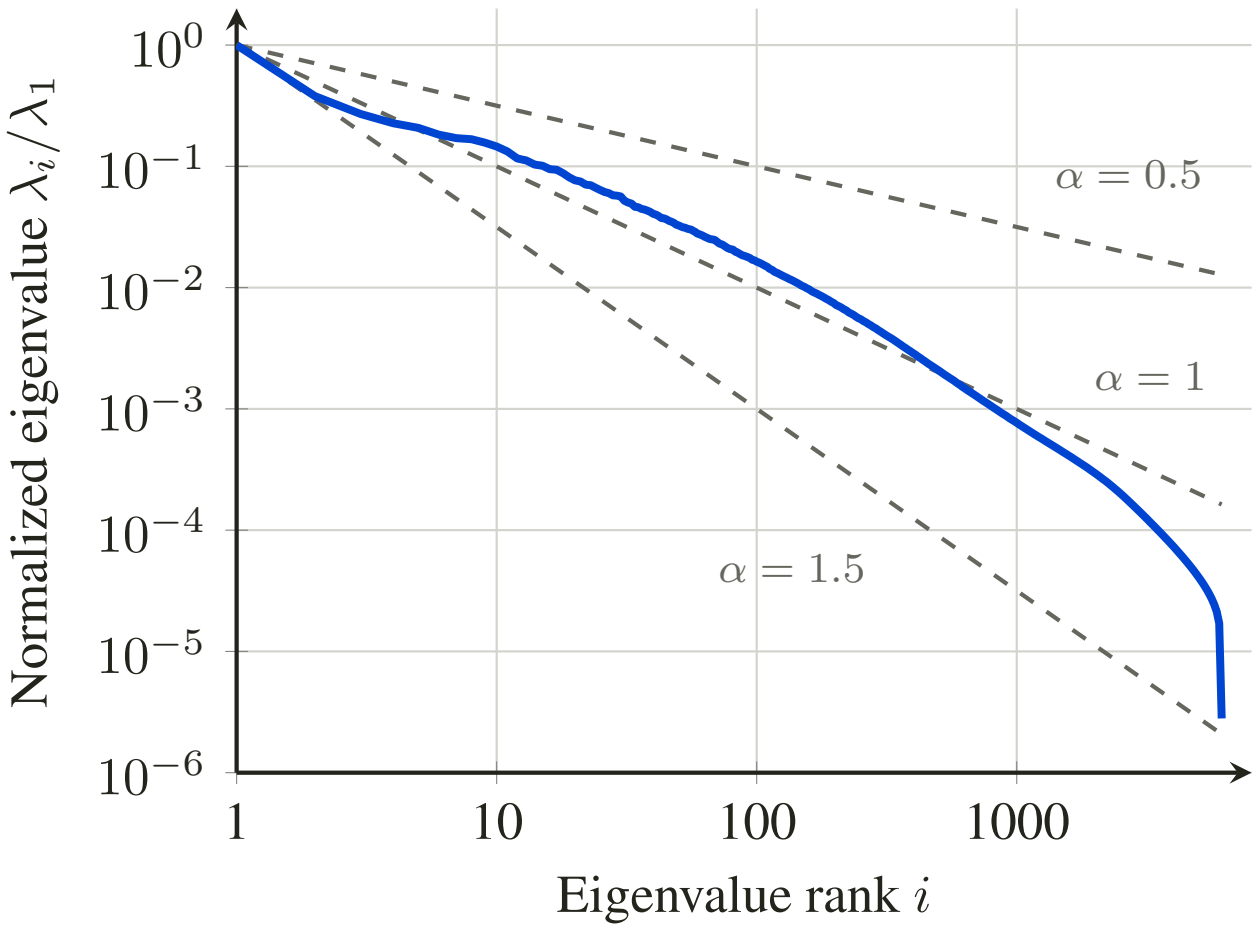

\paragraph{Eigenspectra, Participation Ratio, and RankMe.}
\citet{stringer2019high} show that high-dimensional population responses to visual signals exhibit power-law eigenspectrum decay $\lambda_k \propto k^{-\alpha}$. To diagnose representational capacity directly on held-out web sessions without downstream labels, we analyze the centered empirical covariance spectrum of patch embeddings $Z \in \mathbb{R}^{N \times D}$. We report the following statistics:

\begin{enumerate}
    \item \textbf{Normalized covariance eigenspectrum and power-law exponent $\alpha$.} We compute the ordered eigenvalues $\lambda_1 \ge \lambda_2 \ge \dots \ge \lambda_D \ge 0$ of the $D \times D$ sample covariance matrix $\Sigma = \frac{1}{N - 1}\tilde{Z}^\top \tilde{Z}$, where $\tilde{Z}$ is the centered feature matrix, normalized as $\lambda_k / \lambda_1$, and fit the power-law decay exponent $\alpha$ (Figure~\ref{fig:eigenspectra}).
    \item \textbf{Participation Ratio (PR).} The PR is a measure of effective dimensionality in variance space, defined as
    \begin{equation}
        \mathrm{PR}(\Sigma) = \frac{\left(\sum_{k=1}^{D} \lambda_k\right)^2}{\sum_{k=1}^{D} \lambda_k^2} \in [1, D].
        \label{eq:pr}
    \end{equation}
    A low PR indicates dimensional collapse.
    \item \textbf{RankMe.} Following \citet{garrido2023rankme}, RankMe measures the effective rank as the exponential Shannon entropy of normalized singular values:
    \begin{equation}
        \operatorname{RankMe}(\tilde{Z}) = \exp\!\left(-\sum_{k=1}^{D} p_k \log p_k\right),
        \qquad
        p_k = \frac{\sqrt{\lambda_k}}{\sum_{j=1}^{D} \sqrt{\lambda_j}} + \varepsilon,
        \label{eq:rankme}
    \end{equation}
    with $\varepsilon = 10^{-7}$. In \citet{garrido2023rankme}, RankMe is computed from the singular values of the centered feature matrix $\tilde{Z}$. Because the $D \times D$ centered covariance matrix $\Sigma = \frac{1}{N - 1}\tilde{Z}^\top \tilde{Z}$ has eigenvalues equal to the squared singular values of $\tilde{Z}$ scaled by $\frac{1}{N - 1}$, and this positive scalar cancels identically in the normalization $p_k$, computing RankMe from $\Sigma$ is \emph{mathematically equivalent} to the direct singular-value formulation.
\end{enumerate}

Figure~\ref{fig:eigenspectra} and Table~\ref{tab:diagnostics} show that UX-JEPA exhibits a clean, well-conditioned power-law spectrum with high RankMe and Participation Ratio and no dimensional collapse. All statistics are computed before the per-channel z-scoring of Appendix~\ref{app:ballast-channels}.

\begin{table}[h!]
    \centering
    \begin{tabular}{lrr}
        \toprule
        \textbf{Statistic} & \textbf{Final layer} & \textbf{4-layer concat} \\
        \midrule
        Embedding dimension ($d$) & $\nm{1{,}536}$ & $\nm{6{,}144}$ \\
        RankMe & $\nm{1{,}237.8}$ & $\nm{3{,}452.9}$ \\
        Participation ratio (PR) & $\nm{59.7}$ & $\nm{62.5}$ \\
        Power-law exponent $\alpha$ (ranks $10$--$500$) & $\nm{0.73}$ & $\nm{1.15}$ \\
        \bottomrule
    \end{tabular}
    \caption{Teacher patch eigenspectrum statistics. Statistics are reported for the final encoder layer (depth 40) and the 4-layer concatenated teacher target (depths 13, 22, 31, 40).}
    \label{tab:diagnostics}
\end{table}

\section{World Modeling} \label{sec:world_model}

\begin{figure}[h]
    \centering
    \includegraphics[width=\textwidth]{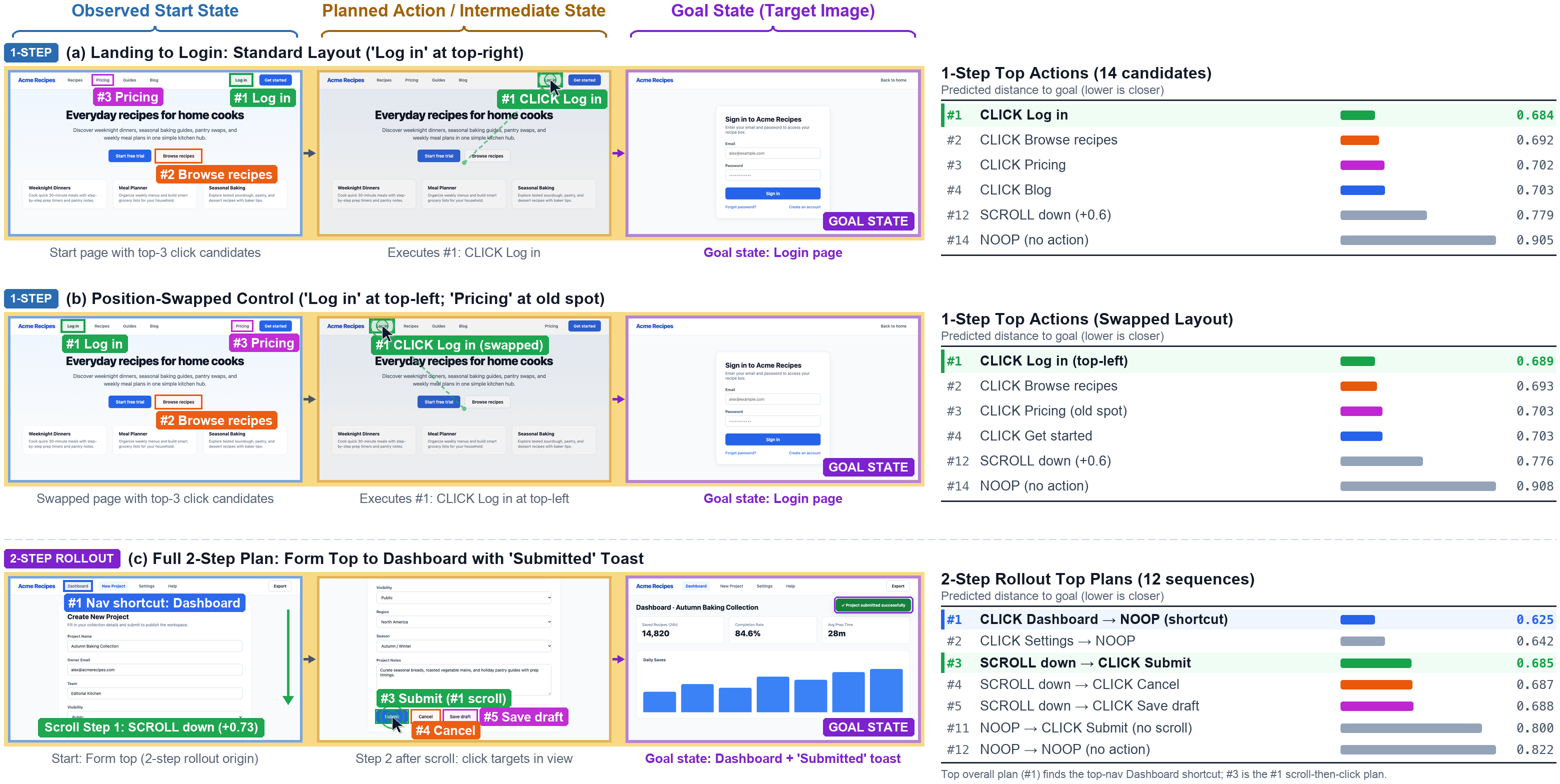}
    \caption{World-model ranking of ground-truth actions against counterfactual actions on web interfaces. To navigate to the login form, the world model prefers the Login button irrespective of placement. In a scenario about reaching a dashboard page with a submission notification, the model prefers navigating to the dashboard directly, and of all actions that begin with a scroll, it prefers the correct one. The AC model never sees the intermediate state and clicks are embedded only using their positions.}
    \label{fig:rollout}
\end{figure}

Recent work has shown the suitability of using visual encoders as world models~\citep{ha2018world,hafner2025dreamerv3,micheli2023iris,bruce2024genie,alonso2024diamond,garrido2024iwm,zhou2024dinowm}. Because UX-JEPA encodes multi-frame web sessions with interactions, its frozen latent space should be well-suited for world modeling user interactions. Following the action-conditioned framework of V-JEPA~2 and V-JEPA~2.1~\citep{assran2025vjepa2,murlabadia2026vjepa21}, we train an action-conditioned latent predictor $P_{\text{AC}}$ directly on top of frozen UX-JEPA teacher representations.

\paragraph{Time-agnostic web action parameterization.}
The world model trains on recordings unused in pretraining and is evaluated on recordings unused in either, both held out by site under the same split. From each \texttt{rrweb} clip of $T$ frames ($3 \le T \le 16$), we freeze the UX-JEPA EMA teacher to obtain layer-normalized per-frame patch latents $z_0, \dots, z_{T-1} \in \mathbb{R}^{P \times D}$ and extract the executed transition action $a_t = (c_t, u_t, p_t)$ between consecutive frames $(t, t+1)$. Each action carries a discrete kind $c_t \in \{\texttt{NOOP}, \texttt{CLICK}, \texttt{SCROLL}, \texttt{INPUT}\}$, a $7$-dimensional continuous payload $u_t$ encoding whether a spatial target exists, normalized screen coordinates $(x, y)$, sub-tile offsets $(\delta x, \delta y) \in [0, 1)^2$ (the pixel position within the $64\times 64$ target tile divided by $64$), scroll displacement $(\Delta x, \Delta y)$, and the target tile coordinate $p_t = (\text{row}_t, \text{col}_t)$. Dwell time is intentionally omitted so predicted state transitions depend solely on interface state and user action.

\paragraph{Frame-causal predictor with spatially grounded action RoPE.}
We project each frame's patch tokens into a $24$-layer, $1024$-wide SwiGLU transformer and construct one action token per transition via $e_t = \mathrm{Emb}(c_t) + W_u u_t$. Tokens are interleaved across time as $[z_0, e_0, z_1, e_1, \dots, z_{T-2}, e_{T-2}]$ under a \emph{block-causal frame attention mask}. Positional geometry is injected through 3-axis axial RoPE~\citep{su2021roformer} over $(t_{\text{idx}}, \text{row}, \text{col})$ with $5$ unrotated (NoPE) pairs per head: spatially localized actions (clicks, inputs, and element scrolls) receive native 2D spatial RoPE at their target tile $p_t$ aligned with the visual patch grid, whereas global actions (document scrolls and no-ops) rotate solely along the temporal index $t_{\text{idx}}$.

\paragraph{Training objective: teacher forcing, autoregressive rollouts, and no-op stability.}
We train $P_{\text{AC}}$ with a three-term latent $\ell_1$ objective over valid viewport patches:
\begin{equation}
    \mathcal{L}_{\text{AC}}
    = \mathcal{L}_{\text{TF}}
    + \lambda_{\text{roll}}\,\mathcal{L}_{\text{rollout}}
    + \lambda_{\text{noop}}\,\mathcal{L}_{\text{noop}},
    \label{eq:ac_loss}
\end{equation}
with $\lambda_{\text{roll}} = 1.0$ and $\lambda_{\text{noop}} = 0.25$. Here, $\mathcal{L}_{\text{TF}}$ supervises parallel 1-step teacher-forced predictions $\hat{z}_{t+1} = P_{\text{AC}}(z_{\le t}, a_{\le t})$ against $z_{t+1}$ across all valid transitions in the clip. To train multi-step coherence for planning, $\mathcal{L}_{\text{rollout}}$ selects the highest-activity contiguous valid action chain of length $n_{\text{roll}} = 2$ in each clip (for example, $\texttt{SCROLL} \to \texttt{CLICK}$), resets context to a cold start at $z_k$, and rolls out $2$ steps autoregressively by feeding $\hat{z}_{k+1}$ back into $P_{\text{AC}}$ to predict $\hat{z}_{k+2}$. Finally, $\mathcal{L}_{\text{noop}}$ directly supervises static stability by evaluating single-step $\texttt{NOOP}$ predictions against the identity target $z_t$.

\begin{table}[t!]
    \centering
    \small
    \setlength{\tabcolsep}{6pt}
    \renewcommand{\arraystretch}{0.95}
    \begin{tabular}{llccccccc}
        \toprule
        \textbf{Metric} & \textbf{Model} & \textbf{Random} & \textbf{Overall} & \textbf{Scroll} & \textbf{Input} & \textbf{All Click} & \textbf{UI Click} & \textbf{Noop} \\
        \midrule
        Recall@1 (\%) & UX-JEPA & $\nm{12.50}$ & $\bm{61.43}$ & $\bm{79.67}$ & $\bm{41.73}$ & $\bm{22.27}$ & $\bm{60.10}$ & $\nm{49.71}$ \\
        & V-JEPA~2.1-ViT-G & & $\nm{48.21}$ & $\nm{58.80}$ & $\nm{41.10}$ & $\nm{14.30}$ & $\nm{30.44}$ & $\bm{61.10}$ \\
        \midrule
        Recall@3 (\%) & UX-JEPA & $\nm{37.50}$ & $\bm{82.15}$ & $\bm{90.88}$ & $\bm{76.79}$ & $\bm{55.91}$ & $\bm{70.22}$ & $\nm{59.84}$ \\
        & V-JEPA~2.1-ViT-G & & $\nm{76.20}$ & $\nm{81.30}$ & $\nm{72.00}$ & $\nm{40.12}$ & $\nm{55.88}$ & $\bm{73.50}$ \\
        \midrule
        MRR & UX-JEPA & $\nm{0.340}$ & $\bm{0.741}$ & $\bm{0.862}$ & $\bm{0.626}$ & $\bm{0.454}$ & $\bm{0.715}$ & $\nm{0.603}$ \\
        & V-JEPA~2.1-ViT-G & & $\nm{0.650}$ & $\nm{0.731}$ & $\nm{0.610}$ & $\nm{0.332}$ & $\nm{0.520}$ & $\bm{0.700}$ \\
        \bottomrule
    \end{tabular}
    \caption{Action-conditioned world model counterfactual retrieval for UX-JEPA and V-JEPA~2.1-ViT-G, each trained with the same approach on its frozen features. Evaluated on 2,048 held-out validation clips by ranking the true next action against 7 hard negatives using 1-step latent $\ell_1$ error. UI Click limits correct targets to UI elements like links and buttons. Overall aggregates all non-Noop actions.}
    \label{tab:world-model}
\end{table}

\paragraph{Evaluation protocol and counterfactual action discrimination.}
We evaluate the learned world model on held-out web sessions by action recall (Table~\ref{tab:world-model} and Figure~\ref{fig:rollout}). Similar to V-JEPA 2~\citep{assran2025vjepa2}, for each real transition $(z_t, a_{\text{true}} \to z_{t+1})$ we predict next latent states in one batched pass for $a_{\text{true}}$ alongside counterfactual candidates: \texttt{NOOP}, reversed-direction scroll (for scroll transitions), and distractor clicks targeting other visible DOM boxes in frame $t$ at least $64$\,px away from the true target. Ranking candidates by $\ell_1$ distance to $z_{t+1}$ directly tests whether the world model resolves localized causal action effects. Across these evaluations, UX-JEPA scores highest on scroll recall and on click recall when the correct click is on a UI element. UX-JEPA achieves $61.43\%$ Recall@1, outperforming V-JEPA~2.1-ViT-G trained with the same approach ($48.21\%$, Table~\ref{tab:world-model}). Over two steps, UX-JEPA ranks the true action pair first among eight candidates in $57.81\%$ of clips from its predicted trajectory and $53.52\%$ from the endpoint alone (Appendix~\ref{app:ac2}).

\section{Related Work} \label{sec:related}

\paragraph{Self-supervised visual representation learning.}
Self-supervised visual pretraining has progressed through several paradigms. Contrastive approaches such as CPC~\citep{oord2018cpc}, SimCLR~\citep{chen2020simclr}, and MoCo~\citep{he2020moco} enforce view invariance via InfoNCE objectives over negative pairs. Non-contrastive self-distillation methods including BYOL~\citep{grill2020byol} and SimSiam~\citep{chen2021simsiam} remove explicit negatives through stop-gradient and predictor asymmetry, while SwAV~\citep{caron2020swav} prevents collapse by mapping views to balanced online cluster assignments via Sinkhorn-Knopp optimal transport. Scaled to Vision Transformers, DINO~\citep{caron2021dino}, MAE~\citep{he2022mae}, and iBOT~\citep{zhou2021ibot} showed that self-distillation and masked patch prediction yield strong dense features, culminating in large curated vision foundation models such as DINOv2~\citep{oquab2023dinov2} and DINOv3~\citep{simeoni2025dinov3}. MSN~\citep{assran2022msn} and CAPI~\citep{darcet2025capi} also use prototype or cluster-assignment targets for masked prediction. In parallel, weakly supervised vision-language encoders like CLIP~\citep{radford2021clip} and SigLIP~2~\citep{tschannen2025siglip2} align images with text captions to obtain strong semantic recognition and reading ability, though often with coarser spatial localization than self-supervised dense encoders.

\paragraph{Joint-embedding predictive architectures.}
Joint-Embedding Predictive Architectures~\citep{lecun2022path} learn representations by predicting latent embeddings of masked targets from visible context rather than reconstructing pixels, avoiding capacity spent on unpredictable low-level detail. I-JEPA~\citep{assran2023ijepa} established this formulation on images with multi-block masking, and V-JEPA~\citep{bardes2024vjepa} extended it to spatiotemporal video tubes. V-JEPA~2~\citep{assran2025vjepa2} scaled latent video prediction to billion-parameter backbones and action-conditioned planning, while V-JEPA~2.1~\citep{murlabadia2026vjepa21} introduced multi-layer deep supervision and distance-weighted context losses to sharpen dense features. Closest in domain, UI-JEPA~\citep{fu2024uijepa} applies JEPA pretraining to short mobile UI screen videos and pairs the encoder with an LLM decoder fine-tuned for a single downstream task, user intent prediction. UX-JEPA differs in objective, input, and scope: it learns dense patch-level features with a prototype-predictive rather than regression loss, encodes variable-rate web sessions of up to $128$ frames spanning hours with continuous-time RoPE and $64\times 64$ convolutional tiles at up to $2048\times 2048$ resolution, and is evaluated as a frozen general-purpose backbone across grounding, extraction, segmentation, code generation, agentic, and world-modeling tasks. UX-JEPA adapts dense multi-layer JEPA to mode-concentrated, action-driven web recordings by replacing smooth $\ell_1$ regression with Sinkhorn-normalized prototype prediction, anchoring short-range masks to DOM content boxes, and introducing strided $64\times 64$ tokenization with continuous 4D RoPE for variable-rate multi-hour sessions.

\paragraph{Screen and GUI understanding.}
Most visual models for interfaces are trained with task or language supervision rather than self-supervision. Pix2Struct~\citep{lee2023pix2struct} pretrains by parsing masked screenshots into simplified HTML, ScreenAI~\citep{baechler2024screenai} and Ferret-UI~\citep{you2024ferretui} train vision-language models on screen annotation, referring and grounding data, CogAgent~\citep{hong2024cogagent} adds a high-resolution cross-attention branch for GUI screenshots, and agent models such as SeeClick~\citep{cheng2024seeclick}, OS-Atlas~\citep{wu2025osatlas} and UI-TARS~\citep{qin2025uitars} are trained end to end for grounding and action. UX-JEPA instead learns a frozen encoder from unlabeled interaction recordings and could serve as the visual backbone of such systems.

\paragraph{Autoregressive and generative world models.}
A major alternative to latent prediction is modeling environment dynamics directly in pixel or discrete visual-token space through autoregressive or diffusion video generation. Large generative video models such as Sora~\citep{brooks2024sora} and Cosmos~\citep{nvidia2025cosmos}, alongside interactive neural simulators including IRIS~\citep{micheli2023iris}, Genie~\citep{bruce2024genie}, DIAMOND~\citep{alonso2024diamond}, and GameNGen~\citep{valevski2024gamengen}, synthesize future frames conditioned on text or control inputs. While these approaches are visually compelling for natural world modeling, allocating capacity to pixel synthesis is expensive and likely fragile on high-resolution web interfaces dominated by small typography, where minor rendering artifacts can degrade downstream reasoning. Latent world models avoid pixel reconstruction by predicting transitions directly in a compact representation space, such as recurrent world models~\citep{ha2018world}, DreamerV3~\citep{hafner2025dreamerv3}, image world models~\citep{garrido2024iwm}, DINO-WM~\citep{zhou2024dinowm}, and V-JEPA~2 AC~\citep{assran2025vjepa2}. For the web, WebDreamer~\citep{gu2024webdreamer} uses an LLM to simulate the outcome of candidate actions in text, and WMA~\citep{chae2025wma} trains a language world model of web transitions for agent planning. UX-JEPA's predictor instead operates on visual latents.

\section{Conclusion}
\label{sec:conclusion}

We introduced \textbf{UX-JEPA}, a visual encoder tailored to the distinct visual and temporal structure of web user interfaces and long-horizon session recordings. Rather than transferring natural-image or fixed-frame-rate video recipes verbatim, UX-JEPA combines a dense prototype-predictive loss, continuous variable-rate 4D RoPE, a shallow $64{\times}64$ strided convolutional tokenizer, and patch-aligned text supervision. Across 24 frozen-backbone web benchmarks spanning grounding, extraction, segmentation, screenshot-to-code generation, and multistep agentic tasks, UX-JEPA outperforms open-source video and image encoders (V-JEPA~2.1, SigLIP~2, and DINOv3) of up to 6.7B parameters with $24\times$ and $64\times$ fewer pretraining FLOPs than SigLIP~2-Giant and DINOv3-7B, while natively encoding up to 128 variable-rate frames spanning up to 4 hours, depending on action density. Moreover, training an action-conditioned predictor over frozen UX-JEPA representations produces an action-discriminative latent world model of web interactions.

\paragraph{Limitations and future work.}
UX-JEPA is specialized for digital interfaces and is not intended to replace general-purpose natural-scene encoders. While the $64{\times}64$ tile grid provides $16\times$ token efficiency for long recordings, ultra-dense 4K desktop layouts (such as ScreenSpot-Pro) still pose a granularity bottleneck where hierarchical zooming or multi-scale refinement would help. Finally, our agentic and world-model evaluations are conducted offline. Coupling UX-JEPA's action-conditioned predictor with online browser agents for lookahead planning and verification, as well as extending pretraining to native desktop and mobile recordings, are promising directions for future work.

\bibliography{paper}

\clearpage
\beginappendix

\FloatBarrier
\section{Hyperparameters and Pretraining Details} \label{app:hyperparams}

Table~\ref{tab:app_pretrain} summarizes the full architecture used in UX-JEPA. 

\begin{table}[h!]
\centering
\small
\caption{UX-JEPA pretraining architecture and optimization hyperparameters. SwiGLU follows \citet{shazeer2020glu} and AdamW~\citep{loshchilov2019adamw}.}
\label{tab:app_pretrain}
\begin{tabular}{ll}
\toprule
\textbf{Component / Parameter} & \textbf{Value} \\
\midrule
\multicolumn{2}{l}{\emph{Backbone Architecture}} \\
Encoder trunk & 40 layers, $D = 1536$, 12 heads ($d_h = 128$), 4 registers \\
FFN & SwiGLU, hidden multiplier $8/3$ (rounded to multiple of 256) \\
Supervised teacher layers & Layers $\{13, 22, 31, 40\}$ with per-layer output LayerNorm \\
Predictor $P_\varphi$ & 24 layers, $D_p = 384$, 6 heads, 1 register, embed MLP hidden $768$ \\
Tokenizer stem & $64\times 64$ tiles, tubelet size $2$ (parallel 1-frame image stem) \\
Stem convolutions & Kernels $(16, 8, 4)$, strides $(4, 2, 4)$, paddings $(2, 0, 0)$, channels $(256, 512, 1536)$ \\
Stem / trunk normalization & Dynamic Tanh (DyT)~\citep{zhu2025dyt} in stem, LayerNorm in trunk \\
Regularization & DropPath $0.1$, Dropout $0.05$, LayerScale init $10^{-4}$ \\
4D continuous axial RoPE & Bases $(10^5, 10^5, 24, 24)$, scales $(0.025, 0.025, 3.0, 3.0)$, 2 heads/ladder, 4 NoPE pairs \\
Interaction conditioning & 2 cursor-frame + 2 click-count ($\log_2(1+c)$) embeddings after stem norm \\
\midrule
\multicolumn{2}{l}{\emph{Prototype Predictive Loss \& Masking}} \\
Prototype heads & Shared mask head (recordings + snapshots) + separate visible head \\
Prototype head MLP & 3-layer GELU MLP ($2048$ hidden $\to 256$ $\ell_2$-normalized bottleneck) \\
Codebook & $K = 65{,}536$ unit-norm prototypes \\
Sharpening & Constant $\tau_s = 0.11$, $\tau_t = 0.05$, 3 distributed Sinkhorn-Knopp iterations \\
Visible context loss & Weight $\lambda_{\text{vis}} = 0.4$ (6-epoch linear ramp), $w_i = \max(d^2, 1)^{-1/4}$ \\
Visible head LR cap & $0.15\times$ base scheduled LR (5-epoch linear warmup from epoch 6) \\
Short-range mask & 16 blocks, spatial scale $0.05$, aspect ratio $[0.4, 1.8]$, content-box anchored \\
Long-range mask & 3 blocks, spatial scale $[0.5, 0.6]$, aspect ratio $[0.4, 1.8]$, unanchored \\
\midrule
\multicolumn{2}{l}{\emph{Text Supervision}} \\
Line head & Cross-attentive latent pooler, $d = 512$, 8 heads, one query per visible text line \\
Text targets & Frozen \texttt{Harrier-0.6B} embeddings~\citep{microsoft2026harrier} \\
Text loss & One-directional InfoNCE, $\tau_{\text{text}} = 0.05$, negatives pooled across all clips in the step, weight $1.0$ \\
\midrule
\multicolumn{2}{l}{\emph{Optimization \& Batching}} \\
Total steps & $105\text{k}$ optimizer steps ($2{,}500$ steps/epoch) \\
Optimizer & Fused AdamW, $\beta = (0.9, 0.999)$, $\epsilon = 10^{-8}$, weight decay $0.05$, grad clip $5.0$ \\
Learning rate schedule & Warmup-stable-decay: $10^{-4} \to 4\times 10^{-4}$ (5 epochs), constant, linear cooldown \\
Teacher EMA momentum & Linear schedule from $0.9955$ to $0.99925$ \\
Global batch per step & $1{,}024$ recording clips + $2{,}048$ snapshots + text \\
Clip length & $2$ to $128$ frames (50\% full-length, 50\% uniform random) \\
Hardware \& precision & $32\times$ NVIDIA H200 GPUs (11 days), \texttt{bfloat16} mixed precision, FA4 \texttt{varlen\_attn} \\
\bottomrule
\end{tabular}
\end{table}

\FloatBarrier
\section{Pretraining FLOPs} \label{app:flops}

We estimate pretraining compute for every encoder with the same vision-trunk approximation,
\begin{equation}
    C_{\text{train}} = 6\, P_{\text{s}} T_{\text{s}} + 2\, P_{\text{t}} T_{\text{t}},
\end{equation}
where the first term is the forward and backward pass of a student trunk with $P_{\text{s}}$ parameters over $T_{\text{s}}$ tokens, and the second the forward pass of the EMA or distillation teacher with $P_{\text{t}}$ parameters over $T_{\text{t}}$ tokens. To keep the accounting uniform across families, we count vision-trunk matrix multiplications only and exclude attention, tokenizer stems, predictors, heads and text towers. Table~\ref{tab:flops} lists the estimates.

For UX-JEPA we count every pretraining stream of the $105$k-step run. Each of the $90$k primary steps processes $1{,}024$ recording clips, $2{,}048$ mixed samples and $1{,}024$ unmasked text-lane samples, for $2.34$M student and $2.70$M teacher tokens. The $15$k cooldown steps render half of the samples at double resolution and average $5.39$M student and $6.10$M teacher tokens per step. This gives $T_{\text{s}} = 2.92\times10^{11}$ and $T_{\text{t}} = 3.34\times10^{11}$, or $2.78\times10^{21}$ FLOPs ($2.44\times10^{21}$ without the text lane). Over $7{,}007$ active H200-hours this corresponds to $110$ TFLOP/s per GPU on trunk matrix multiplications alone.

Baseline token counts follow the published training schedules. SigLIP~2~\citep{tschannen2025siglip2} sees $40$B image-text pairs at $256$ vision tokens each, and we count the vision tower only. DINOv3-7B~\citep{simeoni2025dinov3} trains for $1$M steps at $3.7$M student and $2.1$M teacher tokens per step, and the distilled DINOv3 models train for $1.25$M steps under the frozen 7B teacher, whose own pretraining we do not add. V-JEPA~2~\citep{assran2025vjepa2} trains for $252$k primary and $12$k cooldown steps, with about $25\%$ of the teacher tokens visible to the student. For V-JEPA~2.1~\citep{murlabadia2026vjepa21} we use the batch sizes of its Table~12 ($2{,}304$ images and $128$ videos per step), where the student encoder processes only visible tokens. Its released training configuration uses $4{,}608$ images and $1{,}536$ videos per step, which would raise the ViT-G estimate to about $5.4\times10^{21}$.

\begin{table}[htbp]
    \centering
    \caption{Pretraining compute of all encoders under $C_{\text{train}} = 6 P_{\text{s}} T_{\text{s}} + 2 P_{\text{t}} T_{\text{t}}$, counting vision-trunk matrix multiplications only. The last column is relative to UX-JEPA.}
    \label{tab:flops}
    \small
    \begin{tabular}{lrrrrrr}
        \toprule
        \textbf{Model} & $P_{\text{s}}$ & $T_{\text{s}}$ & $P_{\text{t}}$ & $T_{\text{t}}$ & \textbf{FLOPs} & \textbf{vs.\ UX-JEPA} \\
        \midrule
        UX-JEPA & 1.15\,B & $2.92{\times}10^{11}$ & 1.15\,B & $3.34{\times}10^{11}$ & $2.78{\times}10^{21}$ & $1.0\times$ \\
        \midrule
        V-JEPA 2.1-ViT-g & 1.01\,B & $4.45{\times}10^{10}$ & 1.01\,B & $1.72{\times}10^{11}$ & $6.16{\times}10^{20}$ & $0.22\times$ \\
        V-JEPA 2.1-ViT-B (distilled) & 86\,M & $4.45{\times}10^{10}$ & 2.00\,B & $1.72{\times}10^{11}$ & $7.09{\times}10^{20}$ & $0.26\times$ \\
        V-JEPA 2.1-ViT-L (distilled) & 300\,M & $4.45{\times}10^{10}$ & 2.00\,B & $1.72{\times}10^{11}$ & $7.67{\times}10^{20}$ & $0.28\times$ \\
        V-JEPA 2.1-ViT-G & 2.00\,B & $4.45{\times}10^{10}$ & 2.00\,B & $1.72{\times}10^{11}$ & $1.22{\times}10^{21}$ & $0.44\times$ \\
        V-JEPA 2-ViT-L & 300\,M & $5.66{\times}10^{11}$ & 300\,M & $2.27{\times}10^{12}$ & $2.38{\times}10^{21}$ & $0.85\times$ \\
        V-JEPA 2-ViT-H & 600\,M & $5.66{\times}10^{11}$ & 600\,M & $2.27{\times}10^{12}$ & $4.76{\times}10^{21}$ & $1.71\times$ \\
        V-JEPA 2-ViT-g & 1.01\,B & $5.66{\times}10^{11}$ & 1.01\,B & $2.27{\times}10^{12}$ & $8.01{\times}10^{21}$ & $2.88\times$ \\
        \midrule
        SigLIP 2-B & 86\,M & $1.02{\times}10^{13}$ & -- & -- & $5.28{\times}10^{21}$ & $1.90\times$ \\
        SigLIP 2-L & 303\,M & $1.02{\times}10^{13}$ & -- & -- & $1.86{\times}10^{22}$ & $6.69\times$ \\
        SigLIP 2-So400m & 428\,M & $1.02{\times}10^{13}$ & -- & -- & $2.63{\times}10^{22}$ & $9.46\times$ \\
        SigLIP 2-Giant & 1.10\,B & $1.02{\times}10^{13}$ & -- & -- & $6.76{\times}10^{22}$ & $24.3\times$ \\
        \midrule
        DINOv3-S (distilled) & 21\,M & $4.63{\times}10^{12}$ & 6.70\,B & $2.63{\times}10^{12}$ & $3.58{\times}10^{22}$ & $12.9\times$ \\
        DINOv3-B (distilled) & 86\,M & $4.63{\times}10^{12}$ & 6.70\,B & $2.63{\times}10^{12}$ & $3.76{\times}10^{22}$ & $13.5\times$ \\
        DINOv3-L (distilled) & 300\,M & $4.63{\times}10^{12}$ & 6.70\,B & $2.63{\times}10^{12}$ & $4.35{\times}10^{22}$ & $15.6\times$ \\
        DINOv3-H+ (distilled) & 840\,M & $4.63{\times}10^{12}$ & 6.70\,B & $2.63{\times}10^{12}$ & $5.85{\times}10^{22}$ & $21.0\times$ \\
        DINOv3-7B & 6.70\,B & $3.70{\times}10^{12}$ & 6.70\,B & $2.10{\times}10^{12}$ & $1.77{\times}10^{23}$ & $63.6\times$ \\
        \bottomrule
    \end{tabular}
\end{table}

\FloatBarrier
\section{Development Evaluation Probes}
\label{app:probes}

During development and ablations, checkpoints are evaluated on frozen EMA teacher representations using four probe suites over held-out web session recordings split strictly by website (no site appears in both probe training and validation). Probes read features before the per-channel z-scoring of Appendix~\ref{app:ballast-channels}. Unless noted otherwise, probes read first-tubelet patch features and are compared against either a randomly initialized encoder or an unconditioned/mismatched control. Page-level metadata labels are assigned by an LLM. For page-level metadata probes, rows labeled \texttt{unknown} and classes with fewer than 20 examples on either split are excluded from training and scoring. Table~\ref{tab:app_dev_probes} summarizes all development probes, their architectures, output cardinalities, and metrics.

\begin{table*}[t]
\centering
\scriptsize
\setlength{\tabcolsep}{4pt}
\caption{\textbf{Summary of development evaluation probes.} All probes operate on frozen teacher features over site-isolated splits. Choices denote the number of scored classes, buckets, or output targets.}
\label{tab:app_dev_probes}
\begin{tabular}{lllll}
\toprule
\textbf{Probe} & \textbf{Target / Task} & \textbf{Choices} & \textbf{Probe Architecture} & \textbf{Primary Metric(s)} \\
\midrule
\multicolumn{5}{l}{\textit{Page-Level Metadata Classification (6 fields, vs.\ majority \& random-encoder baselines)}} \\
Page type & Dominant page role (e.g., landing, checkout, docs) & 15 classes & 1-latent pooler + linear & Macro F1, Bal.\ Acc \\
Industry & Site vertical (e.g., software, commerce, finance) & 12 classes & 1-latent pooler + linear & Macro F1, Bal.\ Acc \\
Primary intent & Main user goal (e.g., purchase, search, sign-up) & 12 classes & 1-latent pooler + linear & Macro F1, Bal.\ Acc \\
Interface state & UI state (ready, loading, empty, error, modal, etc.) & 8 classes & 1-latent pooler + linear & Macro F1, Bal.\ Acc \\
Audience & Target audience (B2B, B2C, B2B2C, internal, public) & 5 classes & 1-latent pooler + linear & Macro F1, Bal.\ Acc \\
Content observability & Visibility of primary content (sufficient/partial/insuff.) & 3 classes & 1-latent pooler + linear & Macro F1, Bal.\ Acc \\
\midrule
\multicolumn{5}{l}{\textit{Frame-Level Text, Layout \& Temporal Probes (derived directly from frame annotations)}} \\
Text line count & Bucketed count of visible text lines (edges 1--100) & 8 buckets & 1-latent pooler + linear & Acc, Bal.\ Acc \\
Text area coverage & Bucketed text-box area fraction (edges 0.5\%--20\%) & 6 buckets & 1-latent pooler + linear & Acc, Bal.\ Acc \\
Coarse text layout & Text presence per cell on a $4{\times}4$ spatial grid & 16 binary cells & 1-latent pooler + linear & Cell Acc, Bal.\ Acc \\
Transcript embedding & Unit-norm text embeddings for 4 frames & Continuous ($H{=}4$) & 5-latent pooler + linear & Cosine sim., R@1 \\
\midrule
\multicolumn{5}{l}{\textit{Language-Model Transcript Probe (vs.\ untrained-resampler \& mismatched-clip controls)}} \\
Transcript generation & Generate visible first-frame text transcript & Open-vocab (LM) & latent resampler + Qwen3.5-0.8B & NLL, ROUGE-L \\
Temporal QA & Answer boolean questions about order & Open-vocab (LM) & latent resampler + Qwen3.5-0.8B & Macro F1, Bal. Acc.\\
Time-stretch QA & Choose correct time-stretch among counterfactuals & Open-vocab (LM) & latent resampler + Qwen3.5-0.8B & Macro F1, Bal. Acc.\\
\midrule
\multicolumn{5}{l}{\textit{Text-Conditioned Bounding-Box Localization Probe (vs.\ no-image control)}} \\
UI text localization & Predict presence, bbox, and frame per text query & 8 slots $\times$ 2 frames & 8-slot cross-attention head ($d{=}128$) & F1@IoU 0.5 \\
\bottomrule
\end{tabular}
\end{table*}

\FloatBarrier
\section{Data Curation and Processing} \label{app:data}

\paragraph{Consent and data use.}
Recordings come from organizations that opted in to the use of their session data for training machine-learning models via an explicit account setting with a one-click opt-out available at any time. Organizations under special data agreements or regulatory protections are excluded, namely those under HIPAA business associate agreements or custom master service agreements. End-user consent is governed by each organization's privacy notice, and sites that opted out and elements marked as private are excluded. The recording platform's terms of service already require organizations to redact all personally identifiable information before capture, the de-identification pipeline below is applied on top of that, and any detected leak of personal information results in complete deletion of the affected data. All recordings are de-identified in memory before storage, no researcher accessed unscrubbed data, and the recordings are not released. The use was approved by an internal privacy and legal review. Figures show synthetic pages.

\paragraph{Corpus composition and stratified sampling.}
UX-JEPA pretrains on a mixture of real opted-in web session recordings alongside auxiliary web-page and text-page corpora. Recordings are captured as structured DOM mutation, viewport, cursor, click, and scroll streams (\texttt{rrweb}~\citep{rrweb}) and ranked based on a surfacing score. All sampling decisions are based purely on aggregate statistical features of the recordings. To prevent high-volume websites or idle recordings from dominating the corpus, deterministic sampling enforces a $2\%$ maximum share per site, a $40\%$ quota on high-surfacing score sessions, and marginal balancing across seven behavioral dimensions: session duration, active interaction time, URL count, event count, interaction density, console errors, and capture library. To ensure quality, deficient sessions that do not render are excluded, as are extreme frame aspect ratios.

\paragraph{Fail-closed de-identification.}
De-identification runs after sampling on isolated workers where decrypted sessions reside strictly in memory and fail closed per field so no unscrubbed content can be persisted:
\begin{itemize}
    \item \textbf{DOM, text, and URL scrubbing.} A stateful walker maintains a per-window DOM mirror and scrubs every visible text node, free-text HTML/ARIA attribute, text-rendering CSS property (including custom-property \texttt{var()} chains), inline and fetched SVG markup, console message, and nested JSON payload. PII spans are detected via a neural token-classification Privacy Filter model~\citep{debourcy2026privacyfilter} with Viterbi span decoding~\citep{viterbi1967error} combined with strict deterministic pattern rules. Detected entities are replaced with synthetic pseudonyms, preserving layout and linguistic structure for pretraining. Raw form input values are unconditionally masked. URLs strip userinfo, raw IPs, and ports, and only retain path segments and queries from a strict allowlist. All numbers are redacted.
    \item \textbf{Visual image and SVG scrubbing.} Fetched SVGs are text-scrubbed first and rasterized in sandboxed child processes. All inline and remote images pass through safety and data-mining policy gating, native- and $2\times$-scale face detection (RetinaFace-R50~\citep{deng2020retinaface}) with generative/inpainted replacement, OCR text detection and recognition (PP-OCRv6~\citep{zhang2026ppocrv6}) that scrubs detected PII spans and low-confidence unreadable text boxes, and 1D/2D barcode/QR detection (ZXing~\citep{zxingcpp} and WeChat QR~\citep{opencv_contrib}) replaced with synthetic fake codes. Final stored resolutions are capped relative to each detector's minimum resolvable scale so sub-threshold faces or text cannot survive legibly.
\end{itemize}

\paragraph{Split hygiene and contamination control.}
All session recordings are partitioned using a strict site-disjoint $90/10$ train/validation split, so no website appears in both pretraining and held-out validation. Static web corpora and downstream benchmarks undergo exact SHA-256 screenshot/HTML deduplication and domain-, website-, merchant-, or application-level split isolation (for example, stripping overlapping VisualWebBench domains from Mind2Web connector training, merchant-isolated Klarna splits, website-disjoint SWDE splits, and app-isolated GroundCUA and AMEX splits). The Common Crawl pretraining pages do not overlap with the websites of any downstream benchmark.

\FloatBarrier
\section{Evaluation Protocols and Benchmarks} \label{app:eval}

Table~\ref{tab:results_fullres} reports full-resolution ($1024\times 576$) comparisons where $16\times 16$ reference encoders receive $16\times$ more visual tokens and Table~\ref{tab:app_benchmarks} summarizes all 24 evaluated benchmarks. All benchmarks are used for evaluation only, under their respective licenses.
\begin{table*}[t]
\centering
\scriptsize
\setlength{\tabcolsep}{4pt}
\caption{Overview of the 24 frozen-backbone evaluation benchmarks, probe families, and primary metrics.}
\label{tab:app_benchmarks}
\begin{tabular}{llll}
\toprule
\textbf{Benchmark} & \textbf{Category} & \textbf{Probe Family} & \textbf{Primary Metric(s)} \\
\midrule
VisualWebBench \citep{liu2024visualwebbench} & Web understanding \& QA & VLM (Qwen 3.5-9B) & Element / action grounding accuracy \\
Multimodal-Mind2Web \citep{deng2023mind2web,zheng2024seeact} & Web agent action prediction & VLM + RegionPooler & Vision-only step accuracy \\
WebLINX \citep{lu2024weblinx} & Dialogue element grounding & VLM + RegionPooler & Vision-only step accuracy \\
VisualWebArena \citep{koh2024visualwebarena} & Multimodal web agent & VLM (Qwen 3.5-9B) & Step exact-match accuracy \\
MMBench-GUI L2 \citep{wang2025mmbenchgui} & Multi-platform GUI grounding & Spatial grounding head & Point-in-bbox click accuracy \\
\midrule
SeeClick (ScreenSpot-v2) \citep{cheng2024seeclick} & Cross-platform GUI grounding & Spatial grounding head & Point-in-bbox click accuracy \\
ScreenSpot-Pro \citep{li2025screenspotpro} & High-res desktop GUI grounding & Spatial grounding head & Point-in-bbox click accuracy \\
AMEX \citep{chai2024amex} & Mobile GUI grounding & Spatial grounding head & Point-in-bbox click accuracy \\
Aria-UI \citep{yang2024ariaui} & Web/desktop/mobile grounding & Spatial grounding head & Point-in-bbox click accuracy \\
GroundCUA \citep{feizi2025groundcua} & Desktop GUI grounding & Spatial grounding head & Point-in-bbox click accuracy \\
GUIEnv \citep{chen2024guicourse} & Web OCR \& box grounding & Spatial grounding head & Point-in-bbox click accuracy \\
OS-Atlas \citep{wu2025osatlas} & Desktop element grounding & Spatial grounding head & Point-in-bbox click accuracy \\
\midrule
SWDE (Clean \& Scrubbed) \citep{hao2011swde} & Attribute value extraction & Box ridge probe & 5-shot page-level F1 \\
WCXB \citep{foley2026wcxb} & Main content extraction & Box ridge probe & Page-macro word F1 \\
Dragnet \citep{peters2013dragnet} & Article \& comment extraction & Box ridge probe & Page-macro word F1 \\
CleanEval \citep{baroni2008cleaneval} & Boilerplate removal & Box ridge probe & F1 \\
Klarna \citep{hotti2021klarna} & E-commerce element nomination & Box ridge probe & Macro top-1 accuracy \\
WebUI \citep{wu2023webui} & Accessibility semantic role & Box ridge probe & 69-role macro AUROC \\
Interaction2Code \citep{xiao2024interaction2code} & Post-click state change & Box ridge / retrieval & Trigger-tag AUROC \\
\midrule
WebClasSeg25 \citep{gerber2025webclasseg25} & Dense semantic segmentation & Dense patch ridge & FC mIoU \\
WebSeg20 \citep{kiesel2020webseg20} & Crowdsourced page segmentation & Dense patch ridge & Pixel BCubed F1 \\
\midrule
Design2Code \citep{si2025design2code} & Screenshot-to-code generation & VLM + Playwright & Overall score \\
WebSight \citep{laurencon2024websight} & Screenshot-to-code generation & VLM + Playwright & Overall score \\
Figma2Code \citep{gui2026figma2code} & Screenshot-to-code generation & VLM + Playwright & Overall score \\
\bottomrule
\end{tabular}
\end{table*}

\begin{table}[htbp]
    \centering
    \small
    \setlength{\tabcolsep}{5pt}
    \renewcommand{\arraystretch}{0.94}
    \begin{tabular}{lcccc}
        \toprule
        \textbf{Metric} & \begin{tabular}[c]{@{}c@{}}\textbf{UX-JEPA}\\[-2pt]{\scriptsize(video / img)}\end{tabular} & \textbf{V-JEPA 2.1-ViT-G} & \textbf{SigLIP 2-Giant} & \textbf{DINOv3-7B} \\
        \midrule
        Parameters & $\nm{1.15\text{B}}$ & $\nm{2.00\text{B}}$ & $\nm{1.10\text{B}}$ & $\nm{6.70\text{B}}$ \\
        Patch resolution $1024\times 576$ & $\bm{144}\;(1{\times})$ & $\nm{2304}\;(16{\times})$ & $\nm{2304}\;(16{\times})$ & $\nm{2304}\;(16{\times})$ \\
        Training FLOPs & $\nm{2.8{\times}10^{21}}$ & $\bm{1.2{\times}10^{21}}$ & $\nm{6.8{\times}10^{22}}$ & $\nm{1.8{\times}10^{23}}$ \\
        Max frames & $\bm{128}$ & $\nm{64}$ & $\nm{1}$ & $\nm{1}$ \\
        Max clip duration & $\bm{4\text{h}}$ & $\nm{16\text{s}}$ & -- & -- \\
        \midrule
        \multicolumn{5}{l}{\textit{Grounding (Click / Grounding Acc, \%)}} \\
        \quad SeeClick / ScreenSpot-v2 & $\nm{18.24}\,/\,\nm{18.71}$ & $\nm{14.07}$ & $\nm{17.37}$ & $\bm{19.42}$ \\
        \quad Aria-UI & $\nm{42.49}\,/\,\nm{41.55}$ & $\bm{46.54}$ & $\nm{46.06}$ & $\nm{44.50}$ \\
        \quad OS-Atlas & $\nm{64.54}\,/\,\nm{63.79}$ & $\nm{67.23}$ & $\bm{69.84}$ & $\nm{68.21}$ \\
        \quad GroundCUA & $\nm{17.32}\,/\,\nm{16.19}$ & $\nm{18.34}$ & $\bm{27.29}$ & $\nm{21.97}$ \\
        \quad AMEX & $\nm{79.49}\,/\,\bm{79.81}$ & $\nm{76.30}$ & $\nm{77.99}$ & $\nm{78.93}$ \\
        \quad GUIEnv & $\nm{19.89}\,/\,\nm{19.89}$ & $\nm{12.26}$ & $\bm{25.91}$ & $\nm{19.46}$ \\
        \quad ScreenSpot-Pro 4K & $\nm{3.48}\,/\,\nm{3.35}$ & $\bm{5.44}$ & $\nm{5.38}$ & $\nm{4.55}$ \\
        \quad MMBench-GUI L2 6-OS & $\nm{7.51}\,/\,\nm{8.29}$ & $\nm{12.08}$ & $\nm{11.38}$ & $\bm{13.22}$ \\
        \quad VisualWebBench Elem.\ Ground & $\bm{62.23}\,/\,\nm{55.21}$ & $\nm{31.96}$ & $\nm{48.18}$ & $\nm{39.95}$ \\
        \quad VisualWebBench Action Ground & $\bm{37.86}\,/\,\nm{33.98}$ & $\nm{18.45}$ & $\nm{27.18}$ & $\nm{29.13}$ \\
        \midrule
        \multicolumn{5}{l}{\textit{Extraction \& Page Semantics (\%)}} \\
        \quad CleanEval (F1) & $\nm{92.44}\,/\,\nm{92.48}$ & $\nm{91.92}$ & $\nm{92.48}$ & $\bm{92.91}$ \\
        \quad Dragnet (Word F1) & $\bm{85.02}\,/\,\nm{83.13}$ & $\nm{80.61}$ & $\nm{79.59}$ & $\nm{83.51}$ \\
        \quad WCXB (Word F1) & $\nm{78.52}\,/\,\bm{78.57}$ & $\nm{77.13}$ & $\nm{77.28}$ & $\nm{77.90}$ \\
        \quad SWDE 8 Verticals (5-shot Page F1) & $\nm{32.70}\,/\,\nm{31.06}$ & $\nm{18.46}$ & $\nm{43.22}$ & $\bm{43.65}$ \\
        \quad Klarna (Macro Top-1) & $\nm{40.35}\,/\,\nm{39.81}$ & $\nm{46.51}$ & $\nm{50.79}$ & $\bm{51.39}$ \\
        \quad WebUI 69 ARIA Roles (Macro AUROC) & $\nm{79.24}\,/\,\nm{79.11}$ & $\nm{79.94}$ & $\bm{82.16}$ & $\nm{81.32}$ \\
        \quad Interaction2Code (Trigger-Tag AUROC) & $\bm{75.81}\,/\,\nm{68.81}$ & $\nm{68.76}$ & $\nm{69.76}$ & $\nm{67.58}$ \\
        \midrule
        \multicolumn{5}{l}{\textit{Agentic Multistep (Vision-Only Step Acc, \%)}} \\
        \quad Mind2Web Task & $\nm{19.72}\,/\,\nm{17.92}$ & $\nm{16.88}$ & $\bm{20.16}$ & $\nm{16.28}$ \\
        \quad Mind2Web Website & $\nm{13.54}\,/\,\nm{12.86}$ & $\nm{13.44}$ & $\bm{14.82}$ & $\nm{13.54}$ \\
        \quad Mind2Web Domain & $\nm{15.17}\,/\,\nm{12.09}$ & $\nm{14.66}$ & $\bm{15.20}$ & $\nm{13.52}$ \\
        \quad WebLINX IID & $\nm{28.11}\,/\,\nm{30.61}$ & $\nm{31.80}$ & $\bm{33.05}$ & $\nm{27.85}$ \\
        \quad WebLINX OOD & $\nm{18.21}\,/\,\nm{18.38}$ & $\nm{19.81}$ & $\bm{21.39}$ & $\nm{17.22}$ \\
        \quad VisualWebArena (Step Exact) & $\bm{25.60}\,/\,\nm{24.82}$ & $\bm{25.60}$ & $\nm{25.24}$ & $\nm{24.82}$ \\
        \midrule
        \multicolumn{5}{l}{\textit{Segmentation (\%)}} \\
        \quad WebSeg-20 (BCubed F1) & $\nm{52.79}\,/\,\nm{52.43}$ & $\nm{55.91}$ & $\nm{53.76}$ & $\bm{58.45}$ \\
        \quad WebClasSeg25 (FC mIoU) & $\nm{38.55}\,/\,\nm{39.11}$ & $\nm{38.57}$ & $\nm{31.27}$ & $\bm{43.74}$ \\
        \midrule
        \multicolumn{5}{l}{\textit{Screenshot-to-Code Generation (Overall Score, \%)}} \\
        \quad WebSight $\rightarrow$ HTML & $\bm{53.76}\,/\,\nm{51.15}$ & $\nm{45.10}$ & $\nm{44.75}$ & $\nm{44.18}$ \\
        \quad Design2Code Zero-Shot & $\nm{19.39}\,/\,\bm{24.05}$ & $\nm{18.33}$ & $\nm{20.90}$ & $\nm{20.76}$ \\
        \quad Design2Code-Hard & $\nm{14.26}\,/\,\nm{13.20}$ & $\nm{15.80}$ & $\bm{16.89}$ & $\nm{15.11}$ \\
        \quad Figma2Code & $\nm{24.04}\,/\,\nm{23.47}$ & $\nm{22.24}$ & $\nm{23.80}$ & $\bm{25.52}$ \\
        \bottomrule
    \end{tabular}
    \caption{Full-resolution frozen-backbone comparison across all 24 web benchmarks. At matched pixel resolutions, open source encoders use $16\times$ the tokens. UX-JEPA wins or ties 46 of 87 pairwise comparisons.}
    \label{tab:results_fullres}
\end{table}

\paragraph{Matched-token downsampled protocol.}
Because UX-JEPA operates on $64\times 64$ tiles whereas standard vision backbones (SigLIP~2~\citep{tschannen2025siglip2}, DINOv3~\citep{simeoni2025dinov3}, V-JEPA~2~\citep{assran2025vjepa2}, and V-JEPA~2.1~\citep{murlabadia2026vjepa21}) use $16\times 16$ patches ($16\times$ more tokens at equal pixel resolution), we evaluate all reference encoders at matched patch resolution. Under this protocol, every encoder produces an identical spatial token grid (one token per $64\times 64$ canvas cell), ensuring strictly matched visual token counts and downstream probe capacity across all models.

\paragraph{Why match tokens rather than pixels.}
For long session recordings, the binding constraint is the number of tokens per frame: trunk and probe cost scale with it, and a $16\times 16$ encoder at full resolution spends $2{,}304$ tokens on a single $1024\times 576$ frame, which rules out encoding hours of interaction. The matched-token protocol therefore compares encoders at the operating point that matters for this use case, where every encoder represents the same $64\times 64$ effective area of the input frame per token. How UX-JEPA's stem compresses each $64\times 64$ area into one token is part of the method, and its contribution is isolated separately from the rest of pretraining: the strided convolutional tokenizer adds $+4.1$ development probe F1 over $16\times 16$ patchify on the same data (Table~\ref{tab:ablations}), and the prototype-predictive loss adds $+6.85$ on VisualWebBench element grounding and $+7.59$ on SWDE with tokenizer, data, and schedule held fixed (Table~\ref{tab:proto_swap}). Table~\ref{tab:results_fullres} lifts the token constraint and gives the baselines $16\times$ the tokens at full resolution, shrinking their effective area per token to $16\times 16$ while UX-JEPA stays at $64\times 64$. Finer granularity necessarily sharpens small UI elements and text, so the baselines lead on the benchmarks that depend on them, most notably SWDE, Klarna, several grounding suites, and the Mind2Web and WebLINX splits. UX-JEPA keeps its lead on VisualWebBench element and action grounding, AMEX, Dragnet, WCXB, Interaction2Code, WebSight, and Design2Code Zero-Shot with $1/16$ of the tokens.

\paragraph{Downstream probe families.}
All evaluations keep the visual backbone completely frozen and fall into four probe families:
\begin{enumerate}
    \item \textbf{Box-pooled closed-form ridge probes.} Patch embeddings covered by each rendered element bounding box are pooled across viewports and fed to closed-form $\ell_2$-regularized ridge classifiers (with regularization strength and decision thresholds selected on isolated validation folds).
    \item \textbf{Dense patch segmentation probes.} Row-normalized patch features concatenated with 2D patch coordinates are mapped by a closed-form ridge head to per-patch class distributions and bilinearly upsampled to pixel masks.
    \item \textbf{Spatial GUI grounding probes.} Natural-language queries are encoded once with frozen \texttt{Qwen/Qwen3.5-9B}~\citep{qwen2026qwen35} mean-pooled hidden states. A lightweight grounding head (vision/text projections, 2D Fourier patch positional embeddings, and a sub-patch $(\Delta x, \Delta y)$ offset head) is trained with multi-positive spatial cross-entropy and smooth $\ell_1$ offset regression to predict click coordinates inside target bounding boxes.
    \item \textbf{VLM multimodal connector (\texttt{Qwen/Qwen3.5-9B}).} For generative QA, agentic action prediction, and screenshot-to-code benchmarks, we attach a shared multimodal connector to frozen \texttt{Qwen/Qwen3.5-9B}. Frozen patch embeddings undergo per-channel z-score normalization fitted on training clips, followed by a \texttt{PageResampler} that pools $2\times 2\times 2$ spatiotemporal cells via single-query QK-RMSNorm local attention (with a cell mean-pool residual skip and 3D sinusoidal cell positions) into a $1024$-dim bottleneck. Tasks with candidate bounding boxes additionally pool box features and geometry via a \texttt{RegionPooler}. Visual, region, and delimiter tokens project through a LayerNorm-GELU MLP scaled to Qwen's input embedding RMS around an in-distribution anchor token. Phase~1 trains only the connector with Qwen frozen. Phase~2 attaches LoRA~\citep{hu2022lora} adapters to the language decoder. Code-generation benchmarks render predicted HTML offline in headless Playwright~\citep{playwright} Chromium (with external network requests blocked and bundled Tailwind/placeholder assets) to measure visual fidelity.
\end{enumerate}

\FloatBarrier
\section{Visual History on WebLINX} \label{app:history}

\paragraph{Data.}
We use the element-targeting turns of WebLINX~\citep{lu2024weblinx}, packed per demonstration as sequences of consecutive deduplicated screenshots with their recorded wall-clock timestamps: $16{,}196$ training, $1{,}312$ validation, and $19{,}517$ test turns over the IID split ($1{,}519$) and four out-of-distribution splits (\texttt{vis} $5{,}760$, \texttt{geo} $5{,}134$, \texttt{cat} $3{,}952$, \texttt{web} $3{,}152$). Each turn offers up to $26$ candidate elements ranked by the dense retriever of WebLINX and shuffled per turn so that rank does not leak into position. Turns whose target is missing from the candidates count as incorrect, which caps accuracy at $48.58\%$. Prompts keep the user utterances but drop the textual log of prior actions, so session context must come from the screenshots. This differs from the protocol of Table~\ref{tab:results}, and absolute numbers are not comparable to it.

\paragraph{History and sampling.}
For a turn at frame $f$, the 24-frame setting uses the causal window of the last $N = \min(f+1, 24)$ frames, $10.5$ on average ($9$ median), spanning $189.0$\,s on average ($142.2$\,s median, $2{,}041$\,s maximum). UX-JEPA encodes all $N$ action-timed frames with their timestamps. V-JEPA~2.1-ViT-G encodes $N$ frames sampled at uniform wall-clock times over the same interval with zero-order hold, the last pinned to the current frame, which yields $6.5$ unique frames on average ($5$ median). Both encoders run at matched tokens (V-JEPA~2.1 on frames downscaled $4\times$) and pack frames into 2-frame tubelets. Cursor and click positions of prior frames are given to UX-JEPA through its cursor and click embeddings and drawn onto prior frames for V-JEPA~2.1. The current frame carries no action. The 1-frame setting uses the current frame only.

\paragraph{Probe.}
Both encoders stay frozen. The VLM connector of Appendix~\ref{app:eval} pools each tubelet spatially (no temporal pooling) and adds wall-clock time embeddings, and candidate boxes are pooled on the current frame. One connector is trained jointly for vision-only and vision-plus-text inputs (the latter adds a DOM text summary of each candidate) with frozen Qwen3.5-9B for one epoch, followed by one epoch with LoRA. Each encoder and history length is trained separately with a single seed, and candidates are ranked by first-token logits. Test-time controls evaluate the trained 24-frame models without retraining on the current frame only, on reversed prior frames, and on shuffled prior frames, always keeping the current frame last.

\paragraph{Results.}
History hurts V-JEPA~2.1 on the IID split (Table~\ref{tab:history_full}). Table~\ref{tab:history_order} shows that removing or reordering the history costs UX-JEPA more than V-JEPA~2.1. Part of V-JEPA~2.1's smaller sensitivity to shuffling can come from repeated frames under fixed-rate sampling, which permuting leaves unchanged.

\begin{table}[htbp]
    \centering
    \caption{WebLINX with visual history and no textual action history (\%). Unique frames give mean / median.}
    \label{tab:history_full}
    \small
    \setlength{\tabcolsep}{4pt}
    \begin{tabular}{llcccc}
        \toprule
        \textbf{Encoder} & \textbf{Frames} & \textbf{Unique frames} & \textbf{IID} & \textbf{OOD} \\
        \midrule
        UX-JEPA & 1 & $1.0\,/\,1$ & $25.75$ & $15.27$  \\
        UX-JEPA & 24, action-timed & $10.5\,/\,9$ & $\bm{27.73}$ & $\bm{16.56}$  \\
        \quad $\Delta$ & & & $+1.98$ & $+1.29$  \\
        \midrule
        V-JEPA~2.1-ViT-G & 1 & $1.0\,/\,1$ & $25.61$ & $15.08$  \\
        V-JEPA~2.1-ViT-G & 24, fixed rate & $6.5\,/\,5$ & $21.53$ & $15.39$  \\
        \quad $\Delta$ & & & $-4.08$ & $+0.31$ \\
        \bottomrule
    \end{tabular}
\end{table}

\begin{table}[htbp]
    \centering
    \caption{Test-time temporal controls for the 24-frame models: vision-only macro accuracy over all test splits (\%), with the change from true chronological history in parentheses.}
    \label{tab:history_order}
    \small
    \begin{tabular}{lcccc}
        \toprule
        \textbf{Encoder} & \textbf{Chronological} & \textbf{Current frame only} & \textbf{Reversed} & \textbf{Shuffled} \\
        \midrule
        UX-JEPA & $18.79$ & $14.41$ ($-4.38$) & $14.67$ ($-4.12$) & $16.30$ ($-2.49$) \\
        V-JEPA~2.1-ViT-G & $16.62$ & $13.64$ ($-2.97$) & $14.98$ ($-1.64$) & $15.73$ ($-0.89$) \\
        \bottomrule
    \end{tabular}
\end{table}

\FloatBarrier
\section{Brightness Sensitivity} \label{app:brightness}

We render $S=64$ websites at $B=6$ background brightness levels, from darkest ($b=1$) to lightest ($b=6$), giving $N=384$ renders. For each render $(s,b)$, $Y_{s,b}$ is the mean Rec.~709 pixel luminance $0.2126R + 0.7152G + 0.0722B \in [0,1]$ and $\mu_{s,b} \in \mathbb{R}^D$ is the mean of its $P$ patch embeddings. A tilde denotes centering by the grand mean over all renders ($\tilde{\mu}_{s,b} = \mu_{s,b} - \bar{\mu}$, $\tilde{Y}_{s,b} = Y_{s,b} - \bar{Y}$), and $\Delta$ centering by the site mean ($\Delta\mu_{s,b} = \mu_{s,b} - \bar{\mu}_s$, $\Delta Y_{s,b} = Y_{s,b} - \bar{Y}_s$). Table~\ref{tab:brightness} reports three statistics. The total variance explained is the multivariate $R^2$ of a linear fit of the mean embedding on luminance across all renders,
\begin{equation}
    R^2 = \frac{\big\|\sum_{s,b} \tilde{Y}_{s,b}\, \tilde{\mu}_{s,b}\big\|^2}{\big(\sum_{s,b} \tilde{Y}_{s,b}^2\big)\big(\sum_{s,b} \|\tilde{\mu}_{s,b}\|^2\big)}.
\end{equation}
The dark-light cosine is the mean cosine similarity between the darkest and lightest render of each site,
\begin{equation}
    \cos(\text{dark}, \text{light}) = \frac{1}{S} \sum_{s} \frac{\mu_{s,1}^\top \mu_{s,B}}{\|\mu_{s,1}\|\,\|\mu_{s,B}\|}.
\end{equation}
Finally, $|r(\mathrm{PC}_1, Y)|$ is the absolute Pearson correlation between the within-site luminance $\Delta Y_{s,b}$ and the projection $p_{s,b} = \Delta\mu_{s,b}^\top v_1$ onto the first principal direction $v_1$, the top right singular vector of the $N \times D$ matrix with rows $\Delta\mu_{s,b}$:
\begin{equation}
    |r(\mathrm{PC}_1, Y)| = \frac{\big|\sum_{s,b} \Delta Y_{s,b}\, p_{s,b}\big|}{\sqrt{\big(\sum_{s,b} \Delta Y_{s,b}^2\big)\big(\sum_{s,b} p_{s,b}^2\big)}}.
\end{equation}
At step 50k, luminance explains $2.4\%$ of the embedding variance under the prototype-predictive loss and $11.2\%$ under $\ell_1$ regression. The final UX-JEPA reaches $2.0\%$, against $5.3$--$13.3\%$ for the baselines. Under $\ell_1$, and for every baseline at its highest evaluated resolution (full resolution, or $4\times$ the matched tokens for DINOv3-7B), the first within-site principal direction tracks luminance almost perfectly ($|r| \geq 0.94$).

\begin{table}[htbp]
    \centering
    \caption{Brightness sensitivity of the mean patch embedding over $N=384$ renders (64 websites $\times$ 6 background brightness levels). Lower variance explained and $|r|$, and higher cosine, mean less sensitivity to brightness. The two 50k-step rows train the same recipe with the prototype-predictive loss and with $\ell_1$ regression. UX-JEPA is the final model.}
    \label{tab:brightness}
    \small
    \begin{tabular}{llccc}
        \toprule
        \textbf{Model} & \textbf{Input} & \textbf{Var.\ expl.\ (\%)} $\downarrow$ & $\cos(\text{dark}, \text{light})$ $\uparrow$ & $|r(\mathrm{PC}_1, Y)|$ $\downarrow$ \\
        \midrule
        UX-JEPA & $1024\times576$ ($16\times9$) & $2.0$ & $0.969$ & $0.49$ \\
        UX-JEPA, prototype (50k steps) & $1024\times576$ ($16\times9$) & $2.4$ & $0.970$ & $0.50$ \\
        UX-JEPA, $\ell_1$ (50k steps) & $1024\times576$ ($16\times9$) & $11.2$ & $0.935$ & $0.96$ \\
        \midrule
        V-JEPA 2.1-ViT-G & $256\times144$ (matched tokens) & $10.9$ & $0.912$ & $0.94$ \\
        V-JEPA 2.1-ViT-G & $1024\times576$ (full resolution) & $6.6$ & $0.926$ & $0.97$ \\
        DINOv3-H+ & $256\times144$ (matched tokens) & $5.3$ & $0.895$ & $0.39$ \\
        DINOv3-H+ & $1024\times576$ (full resolution) & $10.6$ & $0.934$ & $0.98$ \\
        DINOv3-7B & $256\times144$ (matched tokens) & $6.7$ & $0.960$ & $0.88$ \\
        DINOv3-7B & $512\times288$ ($4\times$ tokens) & $13.3$ & $0.972$ & $0.97$ \\
        \bottomrule
    \end{tabular}
\end{table}

\FloatBarrier
\section{Two-Step World Model Evaluation} \label{app:ac2}

We evaluate two-step prediction on $2{,}048$ held-out validation clips with two protocols. In the joint action-pair protocol, the predictor rolls out both actions autoregressively and the true pair $(a_1, a_2)$ is ranked against $7$ hard negatives: $(\texttt{NOOP}, \texttt{NOOP})$, $(\texttt{NOOP}, a_2)$, $(a_1, \texttt{NOOP})$, two pairs with a wrong first action $(\tilde{a}_1, a_2)$ and two with a wrong second action $(a_1, \tilde{a}_2)$, where $\tilde{a}$ is a reversed scroll or a DOM-box distractor at least $64$\,px away, as in the one-step protocol. Candidates are scored by the $\ell_1$ distance of either the predicted endpoint $\hat{z}_2$ or the predicted trajectory $(\hat{z}_1, \hat{z}_2)$ to the observed latents. In the step-2-given-rollout protocol, the predictor first rolls out $\hat{z}_1 = P_{\text{AC}}(z_0, a_1)$, then ranks the true $a_2$ against its standard one-step counterfactuals $c_2$ by the $\ell_1$ distance of $P_{\text{AC}}([z_0, \hat{z}_1], [a_1, c_2])$ to $z_2$. Table~\ref{tab:ac2} reports retrieval and rollout error, and Table~\ref{tab:ac2_pairs} breaks the endpoint protocol down by negative type and action pair.

\begin{table}[htbp]
    \centering
    \caption{Two-step counterfactual action retrieval on $2{,}048$ held-out validation clips. Cells give R@1 / R@3 / MRR (\%). The joint action-pair protocols rank the true pair against $7$ hard negatives, and the step-2-given-rollout protocol ranks the true second action against its one-step counterfactuals ($7.72$ candidates on average). Rollout $\ell_1$ errors are measured in the teacher embedding space. The copy baseline is the step-2 endpoint error of predicting $z_0$, $\|z_0 - z_2\|_1$.}
    \label{tab:ac2}
    \small
    \begin{tabular}{lcc}
        \toprule
        \textbf{Protocol} & \textbf{Random} & \begin{tabular}[c]{@{}c@{}}\textbf{UX-JEPA}\\[-2pt]{\scriptsize($40{\times}1536$, 1.15B)}\end{tabular} \\
        \midrule
        Joint pair, endpoint $\hat{z}_2$ & $12.5\,/\,37.5\,/\,34.0$ & $53.52\,/\,77.34\,/\,68.55$ \\
        Joint pair, trajectory $(\hat{z}_1, \hat{z}_2)$ & $12.5\,/\,37.5\,/\,34.0$ & $57.81\,/\,82.42\,/\,72.09$ \\
        Step 2 given rollout & $13.3\,/\,39.8\,/\,35.1$ & $67.19\,/\,82.03\,/\,77.14$ \\
        \midrule
        Rollout $\ell_1$ (step 1 / step 2 / mean) & -- & $0.371\,/\,0.443\,/\,0.407$ \\
        Copy $z_0$, step-2 endpoint $\|z_0 - z_2\|_1$ & -- & $0.538$ \\
        \bottomrule
    \end{tabular}
\end{table}

\begin{table}[htbp]
    \centering
    \caption{Joint action-pair protocol scored on the endpoint $\hat{z}_2$: rate at which the true pair beats each type of negative, and R@1 / R@3 by action pair (\%).}
    \label{tab:ac2_pairs}
    \small
    \begin{tabular}{lc}
        \toprule
        \textbf{Comparison / subset} & \textbf{UX-JEPA (1.15B)} \\
        \midrule
        Beats $(\texttt{NOOP}, \texttt{NOOP})$ & $85.9$ \\
        Beats $(\texttt{NOOP}, a_2)$, skipped step 1 & $76.6$ \\
        Beats $(a_1, \texttt{NOOP})$, skipped step 2 & $81.2$ \\
        Beats all wrong-step-1 pairs $(\tilde{a}_1, a_2)$ & $70.3$ \\
        Beats all wrong-step-2 pairs $(a_1, \tilde{a}_2)$ & $76.6$ \\
        \midrule
        Scroll $\to$ scroll, R@1 / R@3 & $55.4\,/\,80.4$ \\
        Input $\to$ input, R@1 / R@3 & $70.0\,/\,86.0$ \\
        Scroll $\to$ click, R@1 / R@3 & $33.3\,/\,58.3$ \\
        Click $\to$ click, R@1 / R@3 & $7.1\,/\,50.0$ \\
        \bottomrule
    \end{tabular}
\end{table}

\FloatBarrier
\section{Ballast Channels in Backbone Representations}
\label{app:ballast-channels}

When inspecting frozen token representations from the UX-JEPA backbone, we observe a small subset of feature dimensions with disproportionately large activation magnitudes across tokens and clips. We refer to these dimensions as \emph{ballast channels}. Tracing activations through the residual stream indicates that these channels are formed inside the backbone by the bias components of LayerNorm and the SwiGLU FFN, which progressively amplifies a handful of fixed feature directions across depth.

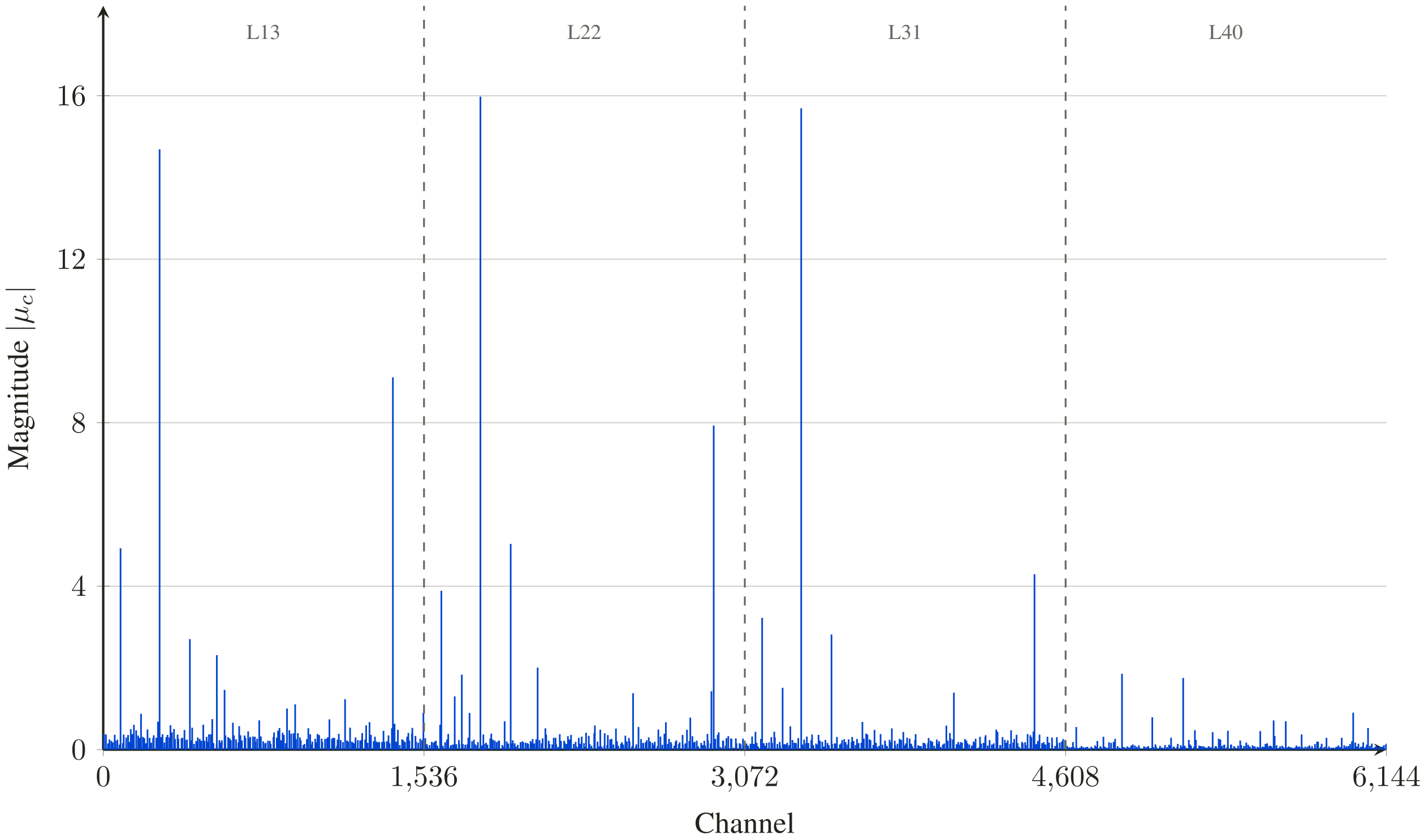
\begin{figure}[t]
\centering
\begin{tikzpicture}
\begin{axis}[
    set layers,
    width=\linewidth, height=0.62\linewidth,
    xmin=0, xmax=6144,
    ymin=0, ymax=18.2,
    axis lines=left,
    axis line style={-stealth, thick, posthogfg},
    every tick label/.append style={posthogfg},
    label style={posthogfg},
    xtick={0,1536,3072,4608,6144},
    scaled x ticks=false,
    ytick={0,4,8,12,16},
    ymajorgrids=true,
    xmajorgrids=false,
    grid style={posthogborder},
    xlabel={Channel},
    ylabel={Magnitude $|\mu_c|$},
    table/col sep=comma,
]

\addplot[
    ycomb,
    posthog-cobalt-darker,
    line width=0.55pt,
    no marks,
] table[x=dim, y=abs_teacher_center] {assets/ballast/patch_center_abs_step105000.csv};

\draw[posthogmuted, dashed, line width=0.6pt] (axis cs:1536,0) -- (axis cs:1536,18.2);
\draw[posthogmuted, dashed, line width=0.6pt] (axis cs:3072,0) -- (axis cs:3072,18.2);
\draw[posthogmuted, dashed, line width=0.6pt] (axis cs:4608,0) -- (axis cs:4608,18.2);

\node[font=\scriptsize, text=posthogmuted, anchor=north] at (axis cs:768,18.0) {L13};
\node[font=\scriptsize, text=posthogmuted, anchor=north] at (axis cs:2304,18.0) {L22};
\node[font=\scriptsize, text=posthogmuted, anchor=north] at (axis cs:3840,18.0) {L31};
\node[font=\scriptsize, text=posthogmuted, anchor=north] at (axis cs:5376,18.0) {L40};

\end{axis}
\end{tikzpicture}
\caption{Per-channel magnitude $|\mu_c|$ of the teacher patch center across the 4 supervised backbone layers (6{,}144 dimensions). A small set of recurring ballast channels spikes up to $|\mu_c| \approx 16$ across intermediate layers (L13, L22, L31) and is damped in the final layer (L40), while 98.9\% of channels remain below $0.5$.}
\label{fig:ballast-histogram}
\end{figure}

Figure~\ref{fig:ballast-histogram} shows the distribution of per-channel magnitudes across the backbone output. Ballast channels are first grown in the tokenizer stem and maintained throughout the backbone by the bias components of the LayerNorm and SwiGLU FFN. Notably, the ballast channels in the stem and the trunk are not the same and zeroing out the stem channels does not affect the backbone channels. The model learns to suppress their readout by lowering the assigned weights. Qualitatively and via diagnostic probes, these ballast channels carry little semantic or layout information. We find weak correlations with global statistics such as overall image brightness and clip length and they do not act as sinks or biases. Their presence does not appear to harm the underlying learned representations. In fact, removing them before or in the trunk post-hoc harms downstream performance. We explored several architectural and post-processing mitigations, including activation truncation, bias removal and stem normalization choices. We found that placing DyT in the stem softens the magnitude of these channels and leads to better downstream performance.

\paragraph{Post-hoc z-score standardization.}
Although the ballast channels do not degrade the backbone representations themselves, their large scale can dominate inner products and Euclidean distances when training probes on frozen features. We find that probe accuracy improves consistently when the features are standardized post hoc after the final layer. Given frozen token features $\mathbf{h}_i \in \mathbb{R}^{d}$, we standardize each channel $c \in \{1, \dots, d\}$ into z-scores using per-channel mean $\mu_c$ and standard deviation $\sigma_c$ estimated across the batch:
\begin{equation}
    \tilde{h}_{i,c} = \frac{h_{i,c} - \mu_c}{\sigma_c + \varepsilon},
\end{equation}
where $\varepsilon > 0$.

\paragraph{Precedent.}
This phenomenon seems related to the \emph{feature dimension outliers} reported in DINOv3 \citep{simeoni2025dinov3} (Appendix~A.2). DINOv3 observes a small set of channel dimensions that take consistently large values across patches and images, grow in magnitude with depth, and carry largely non-informative signals at inference time. DINOv3 notes that these dimensions are harmless when accounted for at readout and that per-channel feature scaling (such as batch normalization) effectively suppresses them for downstream probing on frozen representations. This is consistent with what we find.

\FloatBarrier
\end{document}